\documentclass[10pt,twocolumn,letterpaper]{article}

\usepackage[pagenumbers]{cvpr} 

\newcommand{\TODO}[1]{\textbf{\color{red}[TODO: #1]}}
\renewcommand{\TODO}[1]{}

\usepackage{microtype}

\renewcommand{\paragraph}[1]{\vspace{.5em}\noindent\textbf{#1.}}

\usepackage{booktabs}
\usepackage{multirow}
\usepackage{colortbl}
\definecolor{tabhead}{RGB}{214,230,244}   
\definecolor{tabgroup}{RGB}{170, 199, 239}  
\definecolor{tabalt}{RGB}{224, 235, 250}    
\definecolor{tabfoot}{RGB}{252, 239, 224}   
\definecolor{bestcol}{RGB}{63, 160, 63}     

\newcommand{\openeva}{\textsc{OpenEVA}}
\newcommand{\eva}[1]{\textsc{Eva}-#1}

\newcommand{\std}[1]{{\scriptsize\textpm#1}}
\newcommand{\best}[1]{\textbf{\textcolor{bestcol}{#1}}}

\definecolor{cvprblue}{rgb}{0.21,0.49,0.74}
\usepackage[pagebackref,breaklinks,colorlinks,allcolors=cvprblue]{hyperref}

\def\confName{CVPR}
\def\confYear{2027}

\title{What Matters for Event-Based Asynchronous Neural Networks? A Unified Benchmark and An Empirical Study}

\author{Haiqing Hao$^{1}$, Nikola Zubi\'c$^{2}$, Rong Zou$^{2}$, Zhipeng Sui$^{1}$, Yunfan Ren$^{3}$, \\Davide Scaramuzza$^{2}$, and Wenhui Wang$^{1}$\\
$^{1}$Tsinghua University \;
$^{2}$Robot and Perception Group, University of Zurich \;
$^{3}$Tongji University
}

\begin{document}
\maketitle

\begin{abstract}
Event cameras provide microsecond-latency visual data at the sensor level.
Event-based asynchronous neural networks (EVANNs) bring this low-latency advantage to deep learning by exploiting the sparsity of events for efficient event-by-event inference.
Despite low latency, existing EVANNs still lag behind dense neural networks in accuracy.
What limits their accuracy remains poorly understood.
Existing EVANNs improve accuracy by introducing new asynchronous operators alongside other designs, making it difficult to attribute gains to specific design choices.
Moreover, inconsistent evaluation protocols hinder further study.
To address this, we first present \textsc{OpenEVA}, a unified benchmark that standardizes accuracy evaluation, and enables direct comparison of latency using C++ recurrent implementations on the same CPU.
Based on this, we conduct controlled experiments to disentangle the effect of asynchronous operators from those of other design choices.
Our results show that much of the accuracy gap between existing EVANNs stems from the spatio-temporal context, with spatial context from architecture and temporal context from input, while operator affects consistently on efficiency.
Based on these findings, we improve SSLA-Det by adjusting only the architecture and input, reaching 0.466, 0.387, and 0.229 mAP on Gen1, DSEC-Detection, and PKU-DAVIS-SOD, surpassing the previous best asynchronous method in accuracy with $>$3$\times$ lower computational cost, narrowing the accuracy gap to dense methods by $>$40\%.
Code will be released.
\end{abstract}


\begin{figure}[t]
     \centering
     \begin{subfigure}[b]{0.23\textwidth}
         \centering
         \includegraphics[width=\textwidth]{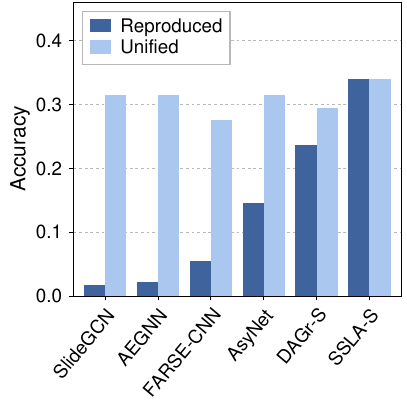}
     \end{subfigure}
     \begin{subfigure}[b]{0.23\textwidth}
         \centering
         \includegraphics[width=\textwidth]{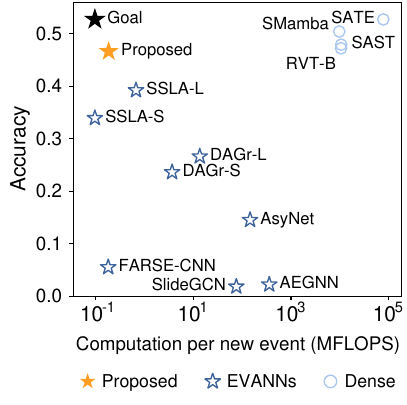}
     \end{subfigure}
     \caption{\textit{Left:} All the EVANNs give similar accuracy on Gen1 once the architecture is unified, showing the strong influence of architecture on accuracy. \textit{Right:} Our model achieves asynchronous state-of-the-art by only adjusting the architecture and the inputs, narrowing the accuracy gap to dense methods (our goal) by $>$40\%.}
     \label{fig:1}
\end{figure}

\section{Introduction}
\label{sec:intro}

Event cameras provide asynchronous visual data with microsecond-level latency \cite{gallego2020event}, which is crucial for latency-sensitive tasks, such as automotive vision \cite{gehrig2024low}, quadrotor obstacle avoidance \cite{falanga2020dynamic}, and vision-based control \cite{paredes2024fully, he2024neuromorphic}.
However, most deep-learning-based methods first accumulate events into dense images and use dense neural networks.
This introduces additional latency, discarding the low-latency advantage of the sensor \cite{gehrig2023recurrent, zubic2023chaos, fan2025eventpillars}.
To fully realize this advantage in deep learning, it is important to design event-based asynchronous neural networks (EVANNs) that process events asynchronously, inputting each new event recurrently and updating predictions with minimal latency \cite{hao2026low, gehrig2024low, santambrogio2024farse}.
This is challenging when events arrive at a high frequency, requiring recurrent updating at a low cost for each new event \cite{hao2026low}.
Existing EVANNs address this by exploiting the inherent spatial sparsity of events, updating only locally affected activations. 
Typical methods include graph-based methods \cite{schaefer2022aegnn, li2021graph, gehrig2024low, li2025asynchronous}, submanifold-based methods \cite{messikommer2020event, santambrogio2024farse}, and methods using state space models (SSMs) \cite{hao2026low, soydan2024s7, schone2024scalable}.

Despite advances, existing EVANNs still lag behind their dense counterparts in accuracy \cite{gehrig2023recurrent, peng2023get, zubic2023chaos, fan2025eventpillars, zubic2024state}.
Improving their accuracy while preserving the low-latency advantage is therefore an important research frontier. However, what actually limits their performance remains poorly understood because of two challenges.
First, existing methods propose new asynchronous operators together with different architectural and training designs, making it difficult to attribute their performance gains to individual components.
A controlled study is thus crucial to disentangle the contributions, answering what matters for EVANNs in accuracy and efficiency.
Second, a unified benchmark for EVANNs is still lacking.
Current studies report accuracy using different protocols and compare efficiency mainly using theoretical FLOPS, without cross-method latency measurements on the same device \cite{hao2026low, gehrig2024low, santambrogio2024farse, schaefer2022aegnn}.
These inconsistencies make it difficult to establish fair comparisons across methods, highlighting the need for a unified benchmark for EVANNs.

To address these two challenges, we introduce \openeva, a unified benchmark for EVANNs.
We implement representative EVANNs in a modular PyTorch library and evaluate their accuracy under a shared protocol across four mainstream datasets.
For efficiency evaluation, we provide C++ recurrent implementations and compare the time required to process a new event on the same CPU.
Based on this benchmark, we conduct extensive controlled experiments to investigate the reasons for the performance differences, answering what matters for the accuracy and efficiency of EVANNs.
The key idea is to separate the effects of asynchronous operators from those of other components and identify where the gains of accuracy and efficiency come from.

Our results show that much of the accuracy gap between existing EVANNs stems from the spatio-temporal context, with spatial context from architecture and temporal context from input, while operator affects consistently on efficiency.
Under a unified architecture and input length, no operator consistently achieves the best accuracy across datasets and settings, whereas their latency differs by $>$1000$\times$ on Gen1.
In contrast, enlarging the context improves the accuracy of almost every operator.
Based on these findings, we present a new EVANN by adjusting previous asynchronous state-of-the-art (SOTA) method SSLA-Det \cite{hao2026low} with only the architecture and the input. 
Our model reaches 0.466, 0.387, and 0.229 mAP on Gen1, DSEC-Detection, and PKU-DAVIS-SOD, surpassing previous SOTA by 0.033 to 0.074 mAP with $>$3$\times$ lower computational cost (\cref{fig:1}), substantially narrowing the gap to dense networks \cite{gehrig2023recurrent, fan2025eventpillars} by more than $40\%$.
Our contributions are summarized as follows:
\begin{itemize}
  \item \openeva, an EVANN benchmark with a unified framework for accuracy and efficiency evaluation, enabling direct cross-method latency comparison.
  \item A controlled study that separates the asynchronous operators from other model components of EVANNs, showing that spatial context from architecture and temporal context from the input strongly affect accuracy, while operator affects consistently on efficiency.
  \item We propose a new EVANN based on the findings by adjusting only the architecture and input of the previous best method SSLA-Det.
  It achieves SOTA accuracy among asynchronous methods with lower cost than the previous best method, narrowing the gap to dense networks.
\end{itemize}

\section{Related Work}
\label{sec:related}

\subsection{Event-Based Asynchronous Neural Networks}
Event-based asynchronous neural networks take raw events as input and update the predictions event-by-event.
They organize raw events into different geometric structures to leverage their sparsity, and use asynchronous operators for efficient event-by-event inference, which can be categorized into graph-based \cite{schaefer2022aegnn, li2021graph, gehrig2024low, dampfhoffer2025graph, verma2026event}, submanifold-based \cite{messikommer2020event, santambrogio2024farse}, point-based \cite{sekikawa2019eventnet}, and sequence-based methods \cite{soydan2024s7, hao2026low, schone2024scalable, kamal2023associative}.

Graph-based methods incrementally build events into a spatio-temporal graph.
SlideGCN \cite{li2021graph} first introduced GNNs for recognition, and AEGNN \cite{schaefer2022aegnn} extended it for detection.
DAGr \cite{gehrig2024low} improved object detection performance by using directed temporal connections and demonstrated its crucial advantage in automotive vision. 
eGSMV \cite{verma2026event} further improved the detection performance by separating the spatial structure from motion information through spatial and temporal event graphs.
In addition to detection, HUGNet2 \cite{dampfhoffer2025graph} also explored GNNs for asynchronous optical flow estimation.
Submanifold-based methods conduct sparse convolutions on the event submanifold.
AsyNet \cite{messikommer2020event} converted sparse convolution into an event-by-event paradigm for recognition and detection.
FARSE-CNN \cite{santambrogio2024farse} introduced an asynchronous submanifold convolution, which showed significant computation reduction in detection.
Point-based methods \cite{sekikawa2019eventnet} applied PointNet-based \cite{qi2017pointnet} architectures for recurrent updating.
Sequence-based methods treat events as tokens and process them using sequence models such as SSMs. 
EventSSM \cite{schone2024scalable} and S7 \cite{soydan2024s7} first introduced SSMs for recognition and SSLA-Det \cite{hao2026low} extended them to object detection.

Several approaches also learn event representations asynchronously, including Matrix-LSTM \cite{cannici2020differentiable}, ALERT-Transformer \cite{turrero2024alerttransformer}, EVA \cite{hao2026maximizing}, Spiking Patches \cite{ohrstrom2026spikingPatches}, and Neural Events \cite{pellerito2026neural}.
These pipelines require downstream dense neural networks to give predictions and are not EVANNs.
Our work focuses on asynchronous detection as it is the core task in this area \cite{gehrig2024low, hao2026low}.
Compared with previous work, we do not contribute a new type of operator, but improve this area via adjusting the architecture and inputs based on our findings from the controlled study.

\subsection{Event-Based Vision Benchmarks}

Several works propose benchmarks in event-based vision, including optical flow estimation \cite{gehrig2021raft}, event-based denoising \cite{ding2023mlb}, video reconstruction \cite{ercan2023evreal} and event-based visual SLAM \cite{zhong2026event}.
Recently, NeuroBench \cite{yik2025neurobench} provided a unified benchmark for artificial neural networks (ANNs) and spiking neural networks (SNNs) in event-based detection, evaluating both accuracy and efficiency in terms of memory, sparsity and computational cost.
STARE \cite{chu2026bridging} benchmarked event-based tracking methods by taking inference time into consideration.
Our \openeva\ evaluates EVANNs which previous benchmarks do not cover. It is unique by providing a unified framework enabling per-event CPU latency benchmarking and direct cross-method comparison, a crucial capability missing from previous work.

\begin{figure*}[ht]
    \centering
    \includegraphics[width=1.0\linewidth]{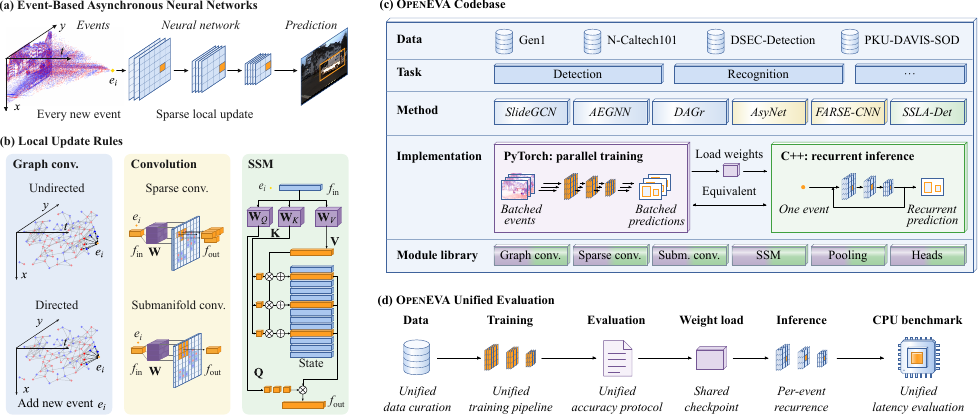}
    \caption{\textbf{Overview of the unified \openeva\ benchmark for EVANNs}. 
    (a) EVANNs take every new event as input and update predictions incrementally. (b) Typical EVANN local update rules, including graph convolution, sparse and submanifold convolution, and state space models. (c) The design of our \openeva\ library, featuring PyTorch implementations for training and C++ implementations for recurrent inference. (d) \openeva\ evaluation framework, providing unified evaluation of EVANNs in accuracy and per-event CPU latency.
    } 
    \label{fig:2}
\end{figure*}

\section{Design of \openeva}
\label{sec:method}

In this section, we present the design of \openeva, a unified benchmark for EVANNs.

\subsection{Preliminary}

We formulate event-based asynchronous neural networks (EVANNs) as the foundation of this work.
Event cameras provide visual data as a sequence of events \(\mathcal{E}=\{e_i = (\mathbf{x}_i, t_i, p_i)\}_{i=1}^L\), where each event \(e_i \) represents an intensity change at the pixel located at \(\mathbf{x}_i \in \mathbb{R}^2\) at time \(t_i\in\mathbb{R}\).
The polarity  \(p_i \in \{+1, -1\}\) represents the direction of the change.
The event sequence is causal from the sensor with \(t_i \leq t_{i+1}\).
Asynchronous event processing is defined as an algorithm taking raw events as input, updating its output every time a new event arrives.
EVANNs are stateful neural network models that process events asynchronously (\cref{fig:2} (a)).
For each new event \(e_i\), the model updates its state \(\mathbf{S}_i\) and produces a new prediction \(\hat{\mathbf{y}}_i\), as
\((\hat{\mathbf{y}}_i, \mathbf{S}_i) = \mathcal{M}(e_i, \mathbf{S}_{i-1})\).
In Supplementary \cref{sec:supp-evanns} we specify the EVANNs and their local update rules illustrated in \cref{fig:2} (b).

The counterpart of asynchronous event processing is synchronous event processing, where events are first converted into dense images, and processed in a synchronous way with dense neural networks.
This introduces additional latency for accumulation and model inference \cite{hao2026maximizing, turrero2024alerttransformer}.
Asynchronous methods reduce this latency, exploiting the low-latency advantages of event cameras.

\subsection{Evaluation of EVANNs}

We propose a unified evaluation framework for EVANNs which target low-latency inference.
There is typically an accuracy-efficiency trade-off.
Scaling the model boosts accuracy but increases latency.
Therefore, it is necessary to evaluate both accuracy and efficiency for a fair comparison.

\subsubsection{Accuracy}
Current EVANNs take object detection as a core task for its crucial application in automotive driving, as demonstrated in \cite{gehrig2024low}.
For this task, average precision (AP) is commonly used as a metric.
However, existing EVANNs report AP under diverse protocols and compare those scores directly.
For example, AsyNet uses AP at intersection-over-union (IOU) threshold 0.5 (AP$_{50}$) with every-point interpolation, and FARSE-CNN uses AP$_{50}$ with eleven-point interpolation \cite{everingham2010pascal, padilla2021comparative}.
AEGNN and SlideGCN use AP averaged on eleven IOU thresholds ranging from 0.0 to 1.0 with every-point interpolation.
DAGr and SSLA-Det use AP averaged on 10 IOU thresholds ranging from 0.5 to 0.95 (COCO mAP) with 101-point interpolation \cite{lin2014microsoft}.

These differences in protocols prevent direct comparison of the results.
To address this problem, we use the COCO protocol, the most commonly used protocol in the area of object detection, to evaluate all the methods \cite{lin2014microsoft}.

\subsubsection{Efficiency}


Following previous work \cite{hao2026low, gehrig2024low}, we measure per-event update latency, defined as the time required for a recurrent model to process one new event. 
This enables direct comparison under the same hardware conditions. 
System-level latency under streaming setting additionally depends on pipelining and paralleling, which is beyond the topic of our work.
Our measured latency serves as a lower bound for the streaming latency.

Current cross-method comparisons mainly use computational cost as a proxy.
A direct cross-method comparison of latency on real devices is missing, because existing methods measure latency under different standards and devices.
Several works use per-event latency on GPUs \cite{santambrogio2024farse, gehrig2024low, schaefer2022aegnn}, where kernel launches introduce overhead for individual recurrent update. 
Other works report latency on ad-hoc accelerators for EVANNs \cite{yang2024evgnn, kneip202625}. 
These methods rely on specific hardware, hindering cross-model comparison.

Following \cite{hao2026low, li2021graph, messikommer2020event}, we use CPU latency as the evaluation standard.
CPU has low launch overhead, making it suitable for timing individual recurrent updates.
We also report computational cost in MACs and FLOPS.

\subsection{Implementation}

We implement \openeva\ as a modular library that contains data preparation, model training and recurrent inference within a unified evaluation pipeline (\cref{fig:2} (c)).

\paragraph{Data and tasks}
\openeva\ provides a common data interface for event camera datasets, including Gen1 \cite{de2020large}, N-Caltech101 \cite{orchard2015converting}, DSEC-Detection \cite{gehrig2024low}, and PKU-DAVIS-SOD \cite{li2023sodformer}.
A detailed description of datasets is provided in Supplementary \cref{sec:supp-data}.
Dataset-specific loading and preprocessing are separated from task-level training and evaluation.
The library is designed to be task-agnostic, providing an interface for any asynchronous task.

\paragraph{Models}
The library includes six representative EVANN models, covering graph-based methods SlideGCN \cite{li2021graph}, AEGNN \cite{schaefer2022aegnn}, DAGr \cite{gehrig2024low}, submanifold-based methods AsyNet \cite{messikommer2020event}, FARSE-CNN \cite{santambrogio2024farse}, and SSM-based method SSLA-Det \cite{hao2026low}.
Their architectures are constructed from reusable modules, including asynchronous operators (e.g. graph convolution, sparse convolution, submanifold convolution and SSM module in \cref{fig:2} (b)), and other modules (e.g. pooling layers, detection heads in \cref{fig:2} (c)).
These modules allow us to change detection heads and the architecture while keeping the asynchronous operator fixed.
The library is implemented purely in PyTorch \cite{paszke2019pytorch} without any custom CUDA extension for good usability and portability.
For reproducibility, all the modules are implemented deterministically.

\paragraph{Training and recurrent inference}
Each method is implemented with a PyTorch module for batched training and accuracy evaluation, and a corresponding C++ module for recurrent inference and latency benchmarking.
The two implementations share the model architecture and weights and are mathematically identical, while organizing computation in different ways.
The C++ implementation loads the trained weights and processes newly incoming events one at a time.
It implements the local update rules introduced in the asynchronous methods (\cref{fig:2} (b)).
In particular, the C++ implementation preserves its intermediate activations, propagates sparse changes from each new event through layers and reuses unchanged results.
An identification check is included in the library and verified all the C++ implementation gives same outputs as their PyTorch counterpart by comparing inference results from two implementations with the same input.
Details for the C++ implementation and identification check are provided in Supplementary \cref{sec:supp-cpp}.

\paragraph{Evaluation framework}
These components form the unified framework illustrated in \cref{fig:2} (d).
For each method, we prepare the data, train the model using the shared training pipeline, and evaluate accuracy with the COCO protocol.
The same model is then loaded into the corresponding C++ implementation, and used to measure per-event latency on the same CPU.
The corresponding MACs and FLOPS are also reported at the same time.
This connects accuracy and efficiency evaluation through the same trained model.
Details are provided in Supplementary \cref{sec:supp-eval}

\section{Results, Findings and Recommendations}
\label{sec:results}

Our experiments address three questions: how existing EVANNs compare under a unified benchmark, what designs matter for their performance differences, and how these findings can improve the accuracy–latency frontier of EVANNs.

\begin{table}[t]
  \caption{\textbf{Benchmark of existing EVANNs with \openeva.} All methods are implemented and retrained with their original model architecture, and then evaluated under our unified protocol. mAP refers to COCO mAP. Latency is the time required to process one new event, measured in C++ on a single core of an AMD EPYC 9654 CPU. For FLOPS and latency, we report the average and standard deviation. Method with best mAP is marked in \best{green}.
  }
  \centering
  \scriptsize
  \setlength{\tabcolsep}{9pt}
  \begin{tabular}{lccc}
    \toprule
    Method & mAP$\uparrow$ & MFLOPS$\downarrow$ & Latency ($\mu$s)$\downarrow$ \\
    \midrule
    \rowcolor{tabgroup}\multicolumn{4}{l}{\emph{Gen1}} \\
    AsyNet & 0.145 & 144.909\,\std{20.962} & 5254.01\,\std{599.44} \\
    \rowcolor{tabalt}SlideGCN & 0.018 & 75.814\,\std{16.227} & 2426.42\,\std{485.30} \\
    AEGNN & 0.022 & 358.735\,\std{255.259} & 13840.30\,\std{9681.24} \\
    \rowcolor{tabalt}FARSE-CNN & 0.055 & 0.180\,\std{0.006} & 9.01\,\std{0.28} \\
    DAGr-S & 0.236 & 3.666\,\std{2.302} & 180.31\,\std{108.54} \\
    \rowcolor{tabalt}DAGr-L & 0.266 & 13.504\,\std{8.521} & 643.36\,\std{397.20} \\
    SSLA-S & 0.339 & 0.096\,\std{0.007} & 6.84\,\std{0.35} \\
    \rowcolor{tabalt}SSLA-L & \best{0.392} & 0.667\,\std{0.050} & 24.70\,\std{1.67} \\
    \midrule
    \rowcolor{tabgroup}\multicolumn{4}{l}{\emph{N-Caltech101}} \\
    AsyNet & 0.438 & 170.070\,\std{16.599} & 5799.06\,\std{461.77} \\
    \rowcolor{tabalt}SlideGCN & 0.334 & 117.133\,\std{8.884} & 4017.73\,\std{272.92} \\
    AEGNN & 0.284 & 166.383\,\std{66.330} & 6486.57\,\std{2509.60} \\
    \rowcolor{tabalt}FARSE-CNN & 0.341 & 0.173\,\std{0.006} & 8.78\,\std{0.32} \\
    DAGr-S & 0.476 & 6.391\,\std{1.562} & 271.81\,\std{63.57} \\
    \rowcolor{tabalt}DAGr-L & \best{0.506} & 21.840\,\std{5.249} & 893.74\,\std{215.51} \\
    SSLA-S & 0.453 & 0.079\,\std{0.004} & 6.24\,\std{0.24} \\
    \rowcolor{tabalt}SSLA-L & 0.502 & 0.544\,\std{0.026} & 22.53\,\std{1.18} \\
    \midrule
    \rowcolor{tabgroup}\multicolumn{4}{l}{\emph{DSEC-Detection}} \\
    AsyNet & 0.119 & 279.702\,\std{17.471} & 13615.19\,\std{502.23} \\
    \rowcolor{tabalt}SlideGCN & 0.008 & 87.698\,\std{17.102} & 2766.77\,\std{510.11} \\
    AEGNN & 0.018 & 468.592\,\std{387.825} & 19193.42\,\std{15889.12} \\
    \rowcolor{tabalt}FARSE-CNN & 0.021 & 0.182\,\std{0.007} & 9.60\,\std{0.53} \\
    DAGr-S & 0.165 & 5.993\,\std{3.167} & 290.99\,\std{127.01} \\
    \rowcolor{tabalt}DAGr-L & 0.180 & 22.275\,\std{11.896} & 1017.05\,\std{474.34} \\
    SSLA-S & 0.272 & 0.133\,\std{0.029} & 8.31\,\std{1.52} \\
    \rowcolor{tabalt}SSLA-L & \best{0.323} & 0.926\,\std{0.205} & 31.45\,\std{6.40} \\
    \midrule
    \rowcolor{tabgroup}\multicolumn{4}{l}{\emph{PKU-DAVIS-SOD}} \\
    AsyNet & 0.064 & 173.813\,\std{22.989} & 6360.39\,\std{641.10} \\
    \rowcolor{tabalt}SlideGCN & 0.008 & 97.866\,\std{13.265} & 3042.14\,\std{360.54} \\
    AEGNN & 0.006 & 248.362\,\std{162.801} & 9538.67\,\std{6211.93} \\
    \rowcolor{tabalt}FARSE-CNN & 0.019 & 0.197\,\std{0.006} & 10.09\,\std{0.32} \\
    DAGr-S & 0.138 & 6.968\,\std{2.382} & 320.35\,\std{94.59} \\
    \rowcolor{tabalt}DAGr-L & 0.156 & 25.785\,\std{8.999} & 1127.89\,\std{348.95} \\
    SSLA-S & 0.162 & 0.118\,\std{0.008} & 7.96\,\std{0.46} \\
    \rowcolor{tabalt}SSLA-L & \best{0.196} & 0.819\,\std{0.056} & 30.50\,\std{1.98} \\
    \bottomrule
  \end{tabular}
  \label{tab:openeva}
\end{table}

\subsection{Experimental settings}

\paragraph{Faithful benchmarking}
For the benchmark in \cref{sec:results-openeva}, we preserve each method’s asynchronous operator and original network architecture, including its detection head, depth, and width.
We also keep method-specific input and preprocessing configurations.
The target is to faithfully benchmark existing works under a common evaluation protocol.
Detailed settings are provided in Supplementary \cref{sec:supp-faithful}.

\paragraph{Unified comparisons}
In the study on detection head, we keep the model and training settings used for each method in the faithful benchmark and change only its detection head.
For other controlled experiments in \cref{sec:results-matters}, we train all the models under identical settings for a fair comparison.
We train with batch size 32, AdamW optimizer \cite{loshchilov2018decoupled} with learning rate $10^{-3}$ for 100K steps.
The learning rate is determined by a grid search from $\{10^{-2}, 10^{-3}, 10^{-4}\}$ and we find $10^{-3}$ best for all the models.
A cosine learning rate scheduler is used for all the models, with a warm up of 2K steps, and a minimum learning rate of $5\times10^{-5}$.
We use exponential model average (EMA) \cite{izmailov2018averaging} with decay 0.9999 to stabilize training.
For each dataset, we use identical data augmentation across all the models and we provide detailed settings in Supplementary \cref{sec:supp-control}.

\paragraph{Metrics}
All results, including accuracy, computational cost, and latency, are measured on the test set, with the model that has the best validation mAP.
Having observed stable accuracy across random seeds, we report accuracy with seed 2026.
For data-dependent computational cost and latency, we report means and standard deviations over ten fixed test samples on a single core of an AMD EPYC 9654 CPU.

\subsection{Unified Benchmarking of EVANNs}
\label{sec:results-openeva}

Following the unified evaluation framework with \openeva, we retrain all the EVANNs and the results are summarized in \cref{tab:openeva}.
Extended results are provided in Supplementary \cref{tab:openeva-full}.
Under the unified protocol, the methods exhibit large gaps in accuracy.
The mAP ranges from 0.018 to 0.392 on Gen1, from 0.008 to 0.323 on DSEC-Detection, and from 0.006 to 0.196 on PKU-DAVIS-SOD.
Surprisingly, on these three datasets, AEGNN, SlideGCN and FARSE-CNN stay below 0.06 mAP, well below the most accurate methods.
To show that our reimplementations are faithful and are not the reason for the low accuracy, we evaluate our retrained models according to their original evaluation metrics.
Supplementary \cref{sec:supp-original-ap} specifies the definitions of original metrics and compares our retrained models with the published scores, showing that our reimplementations are faithful.
Latency also spans more than 1000$\times$ between methods.

The frequently used N-Caltech101 dataset is less discriminative for event-based object detection.
On N-Caltech101, the mAP ranges only from 0.284 to 0.506, while AEGNN and SlideGCN, which stay below 0.03 mAP on the other three datasets, reach 0.284 and 0.334.
With a single annotated object per sample and no small objects, the dataset does not test whether a method can localize multiple objects of different sizes.
Therefore, in the following experiments, we conduct comparison only on the other three datasets, and a detailed discussion is provided in Supplementary \cref{sec:supp-ncaltech}.

\subsection{What Matters for Accuracy and Efficiency?}
\label{sec:results-matters}

The benchmark aligns the evaluation metrics, while the neural network architecture, including detection head, depth, and width, is kept unchanged to give a faithful comparison of existing methods.
To further study where the accuracy gaps come from, here we conduct controlled experiments and try to answer \emph{what really matters for the accuracy and efficiency of EVANNs?}
The key idea is to disentangle the contribution of asynchronous operators from the other components, including detection head, architecture, and input.


\begin{figure}[t]
    \centering
    \includegraphics[width=\linewidth]{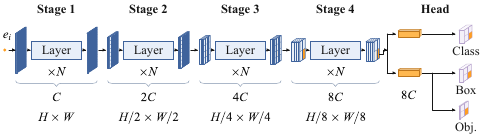}
    \caption{\textbf{Unified neural network architecture.} The unified architecture consists of 4 stages, each containing $N$ layers. Between stages, the width $C$ is doubled, and the spatial resolution is downsampled by 2$\times$. A unified asynchronous YOLOX detection head is used, with only 1$\times$1 convolutions that update only the changed positions from the backbone.}
    \label{fig:3}
\end{figure}

We consider five different asynchronous operators and place them in the same settings for comparison.
As shown in \cref{fig:2} (b), the asynchronous operators include graph convolution on undirected graphs from \cite{schaefer2022aegnn, li2021graph} and on directed graphs from \cite{gehrig2024low}, sparse convolution from \cite{messikommer2020event}, submanifold convolution from \cite{santambrogio2024farse} as well as SSM from \cite{hao2026low}.
We first unify the detection head within their original architecture.
Then, we unify the neural network architecture, making the difference from operators only.
The unified architecture has four stages and an asynchronous YOLOX head (\cref{fig:3}).
For each stage, the same number of spatial aggregations is applied, which is determined by the number of layers \(N\).
We also study the effect of input event sequence length.
We use \textsc{Eva} prefix to denote the unified models with the operators from the original model in our controlled study.
In particular, \textsc{Eva}-Graph uses the graph convolution shared by AEGNN and SlideGCN.

\subsubsection{Effect of detection head}


\begin{figure}[t]
    \centering
    \begin{subfigure}[t]{0.5\linewidth}
        \centering
        \captionsetup{
            justification=raggedright,
            singlelinecheck=false,
            margin={0.181\linewidth,0pt}
        }
        \subcaption{Gen1}
        \includegraphics[width=\linewidth]{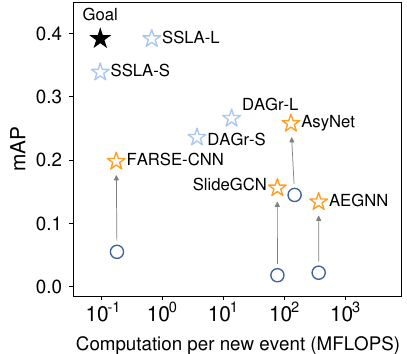}
    \end{subfigure}\hfill
    \begin{subfigure}[t]{0.5\linewidth}
        \centering
        \captionsetup{
            justification=raggedright,
            singlelinecheck=false,
            margin={0.181\linewidth,0pt}
        }
        \subcaption{N-Caltech101}
        \includegraphics[width=\linewidth]{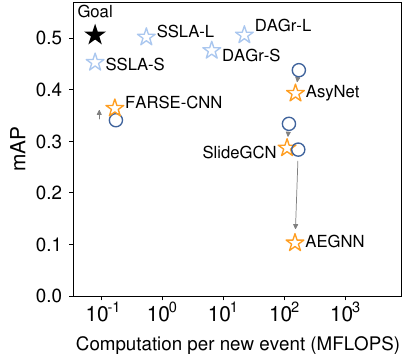}
    \end{subfigure}

    \begin{subfigure}[t]{0.5\linewidth}
        \centering
        \captionsetup{
            justification=raggedright,
            singlelinecheck=false,
            margin={0.181\linewidth,0pt}
        }
        \subcaption{DSEC-Detection}
        \includegraphics[width=\linewidth]{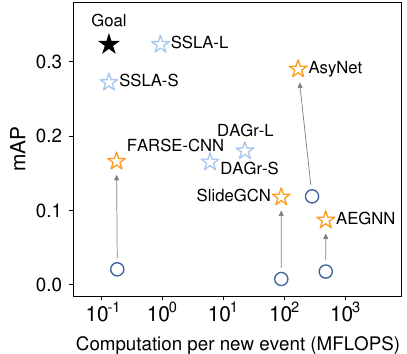}
    \end{subfigure}\hfill
    \begin{subfigure}[t]{0.5\linewidth}
        \centering
        \captionsetup{
            justification=raggedright,
            singlelinecheck=false,
            margin={0.181\linewidth,0pt}
        }
        \subcaption{PKU-DAVIS-SOD}
        \includegraphics[width=\linewidth]{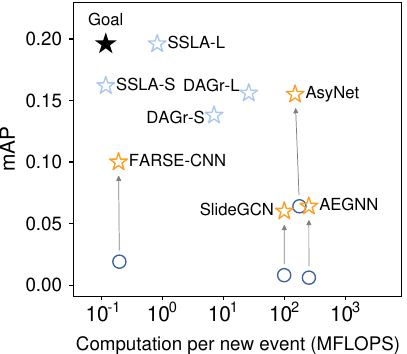}
    \end{subfigure}

    \includegraphics[width=0.5\linewidth]{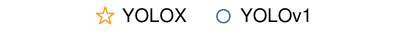}
    \caption{\textbf{Effect of detection heads.}}
    \label{fig:4}
\end{figure}

We first unify the detection head for all the methods to YOLOX \cite{ge2021yolox}.
The results are shown in \cref{fig:4}, with extended results provided in Supplementary \cref{tab:head}.
For methods originally using YOLOv1 (AsyNet, SlideGCN, AEGNN, FARSE-CNN), changing the detection head to a shared YOLOX consistently improves the mAP on Gen1, DSEC-Detection, and PKU-DAVIS-SOD by 0.052 to 0.171.
The per-event latencies change by a factor of $0.33\times$ to $1.07\times$, showing a gain in the accuracy-efficiency trade-off.
An exception is the N-Caltech101 dataset, where the same replacement lowers the accuracy of three of the four methods.

\subsubsection{Effect of model architecture}

\begin{table}[htb]
  \caption{\textbf{Results of the unified architecture.} We compare asynchronous operators under the same architecture. Model with best mAP is marked as \best{green} in each setting.}
  \centering
  \scriptsize
  \setlength{\tabcolsep}{8.8pt}
  \begin{tabular}{lccc}
    \toprule
    Model & mAP$\uparrow$ & MFLOPS$\downarrow$ & Latency ($\mu$s)$\downarrow$ \\
    \midrule
    \rowcolor{tabgroup}\multicolumn{4}{l}{\emph{Gen1, two spatial aggregations per stage}} \\
    \eva{SSLA} & 0.215 & 0.037\,\std{0.003} & 3.14\,\std{0.14} \\
    \rowcolor{tabalt}\eva{AsyNet} & 0.195 & 15.409\,\std{1.501} & 494.40\,\std{41.31} \\
    \eva{DAGr} & 0.208 & 4.291\,\std{1.645} & 187.56\,\std{68.57} \\
    \rowcolor{tabalt}\eva{Graph} & \best{0.220} & 30.765\,\std{8.705} & 1363.65\,\std{324.88} \\
    \eva{FARSE} & 0.204 & 0.196\,\std{0.015} & 13.98\,\std{0.69} \\
    \midrule
    \rowcolor{tabgroup}\multicolumn{4}{l}{\emph{Gen1, four spatial aggregations per stage}} \\
    \eva{SSLA} & \best{0.339} & 0.096\,\std{0.007} & 6.84\,\std{0.35} \\
    \rowcolor{tabalt}\eva{AsyNet} & 0.314 & 81.656\,\std{11.814} & 2590.32\,\std{342.35} \\
    \eva{DAGr} & 0.295 & 25.721\,\std{12.829} & 1120.15\,\std{541.11} \\
    \rowcolor{tabalt}\eva{Graph} & 0.315 & 186.041\,\std{65.411} & 9927.57\,\std{2562.73} \\
    \eva{FARSE} & 0.275 & 0.458\,\std{0.032} & 39.43\,\std{1.53} \\
    \midrule
    \rowcolor{tabgroup}\multicolumn{4}{l}{\emph{DSEC-Detection, two spatial aggregations per stage}} \\
    \eva{SSLA} & 0.173 & 0.061\,\std{0.013} & 4.55\,\std{0.73} \\
    \rowcolor{tabalt}\eva{AsyNet} & \best{0.206} & 16.511\,\std{2.068} & 532.84\,\std{56.49} \\
    \eva{DAGr} & 0.173 & 12.889\,\std{3.872} & 572.59\,\std{136.06} \\
    \rowcolor{tabalt}\eva{Graph} & 0.170 & 159.826\,\std{51.781} & 6940.17\,\std{1947.23} \\
    \eva{FARSE} & 0.104 & 0.199\,\std{0.022} & 14.62\,\std{1.20} \\
    \midrule
    \rowcolor{tabgroup}\multicolumn{4}{l}{\emph{DSEC-Detection, four spatial aggregations per stage}} \\
    \eva{SSLA} & 0.272 & 0.133\,\std{0.029} & 8.31\,\std{1.52} \\
    \rowcolor{tabalt}\eva{AsyNet} & \best{0.310} & 92.327\,\std{17.829} & 2927.47\,\std{529.09} \\
    \eva{DAGr} & 0.245 & 95.509\,\std{37.412} & 4521.33\,\std{1436.29} \\
    \rowcolor{tabalt}\eva{Graph} & 0.237 & 1295.289\,\std{551.642} & 58365.62\,\std{21167.76} \\
    \eva{FARSE} & 0.167 & 0.463\,\std{0.047} & 40.20\,\std{2.43} \\
    \midrule
    \rowcolor{tabgroup}\multicolumn{4}{l}{\emph{PKU-DAVIS-SOD, two spatial aggregations per stage}} \\
    \eva{SSLA} & 0.109 & 0.046\,\std{0.003} & 3.75\,\std{0.21} \\
    \rowcolor{tabalt}\eva{AsyNet} & \best{0.124} & 17.155\,\std{1.102} & 546.51\,\std{31.70} \\
    \eva{DAGr} & 0.115 & 7.423\,\std{1.296} & 325.00\,\std{51.82} \\
    \rowcolor{tabalt}\eva{Graph} & 0.121 & 40.808\,\std{8.618} & 1769.96\,\std{369.93} \\
    \eva{FARSE} & 0.100 & 0.243\,\std{0.017} & 16.35\,\std{0.89} \\
    \midrule
    \rowcolor{tabgroup}\multicolumn{4}{l}{\emph{PKU-DAVIS-SOD, four spatial aggregations per stage}} \\
    \eva{SSLA} & 0.162 & 0.118\,\std{0.008} & 7.96\,\std{0.46} \\
    \rowcolor{tabalt}\eva{AsyNet} & \best{0.174} & 96.638\,\std{11.538} & 3049.22\,\std{333.05} \\
    \eva{DAGr} & 0.153 & 47.258\,\std{9.794} & 2140.99\,\std{433.68} \\
    \rowcolor{tabalt}\eva{Graph} & 0.171 & 263.721\,\std{58.963} & 11755.17\,\std{2863.70} \\
    \eva{FARSE} & 0.134 & 0.556\,\std{0.036} & 44.53\,\std{2.10} \\
    \bottomrule
  \end{tabular}
  \label{tab:arch}
\end{table}

We then unify the model architecture, and the results are summarized in \cref{tab:arch}. Supplementary \cref{tab:arch-full} provides extended results.
With the neural network architecture unified, the accuracy differences become substantially smaller, while large latency differences persist.
On Gen1, the five operators achieve 0.195–0.220 mAP with two spatial aggregations per stage and 0.275–0.339 with four, compared with 0.018–0.392 among the original complete designs.
While SSLA-L leads on the three discriminating datasets in the benchmark \cref{tab:openeva}, its accuracy advantage is no longer consistent after the architecture is unified.
On the contrary, although AEGNN and SlideGCN give low performance with their original architecture, \textsc{Eva}-Graph achieves the highest accuracy on Gen1 with 2 layers per stage, with even lower latency (1363 $\mu$s vs. 2426 $\mu$s).
No operator consistently leads on all the three datasets, suggesting that the operator itself is not the unique determining factor for accuracy.

In contrast, per-event latency differs by factors of 434–1525 with two aggregations and 1451–7024 with four.
\textsc{Eva}-SSLA is consistently the fastest, although it is not consistently the most accurate.
These results distinguish the roles of the operator in accuracy and efficiency.
Its accuracy advantage varies with the architecture and dataset, whereas its effect on per-event cost remains substantial.

Architecture produces a more consistent accuracy improvement across operators.
With stage widths, head, and input fixed, increasing spatial aggregations per stage from two to four improves all five operators on the three datasets.
The mean gains are 0.099 mAP on Gen1, 0.081 on DSEC-Detection, and 0.045 on PKU-DAVIS-SOD.
Per-event latency increases by 1.8×–8.4×, showing that the cost of obtaining these gains remains dependent on the operator.

To quantitatively compare the contributions of architecture and operator to accuracy, we apply a descriptive two-factor analysis of variance decomposition to the mAP results in \cref{tab:arch} \cite{montgomery2010design}.
The architectural change accounts for 69.0\% of the variation, compared with 28.3\% for changing operators, showing the strong effect of architecture on accuracy.
Supplementary \cref{sec:supp-quant} provides per-dataset results and sensitivity analysis.

\subsubsection{Effect of input length}


\begin{figure}[t]
    \centering
    \includegraphics[width=\linewidth]{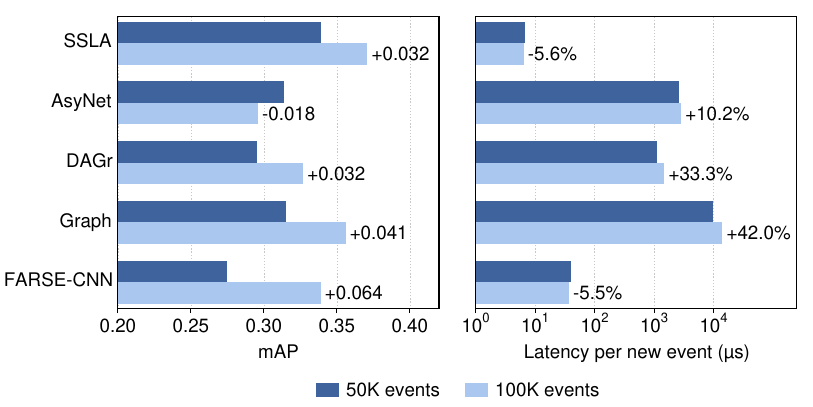}
    \caption{\textbf{Effect of changing input sequence length.} The models are unified in architecture. Here we abbreviate the \textsc{Eva} prefix for each method for brevity. We train each model on the Gen1 dataset with 50K and 100K input events.}
    \label{fig:5}
\end{figure}

We also enlarge temporal context by increasing the input from 50K to 100K events on Gen1 with the four-aggregation architecture for each operator.
The results are illustrated in \cref{fig:5} and extended results are provided in Supplementary \cref{tab:length-full}.
While four of the five operators improve in accuracy, \textsc{Eva}-AsyNet decreases by 0.018.
This exception is consistent with the lack of temporal modeling in the sparse convolution of AsyNet \cite{messikommer2020event}.
Per-event latency decreases slightly for \textsc{Eva}-SSLA and \textsc{Eva}-FARSE, and increases for the other three, giving an overall ratio of 0.94×–1.42× relative to 50K events.
This is consistent with graph convolution and sparse convolution, where the computation is affected by the sparsity of the input, while longer input sequences can give less sparsity.
Together with the spatial-aggregation experiment, this shows that enlarging the spatio-temporal context improves almost every operator, with different consequences for per-event efficiency.

\subsubsection{Recommendations}

Our controlled study suggests that \emph{spatial context from architecture and temporal context from input have a strong influence on accuracy, while operator affects consistently on efficiency.}

These findings lead to two recommendations for future work.
First, comparisons of EVANNs must align the architecture and input settings to disentangle the contributions.
Second, EVANN design should provide operators with effective architectures and sufficient spatio-temporal context to realize their accuracy potential.
Operator innovation alone should not be expected to compensate for limitations in the detection head, spatial aggregation, or inputs.

\subsection{Improving EVANNs via Architecture and Input}
\label{sec:results-sota}

\begin{table}[t]
  \caption{\textbf{Ablation study.}
  We study the effect of different changings in \textsc{Eva}-SSLA+.
  $\Delta$ refers to the changes compared with baseline (SSLA-S). \#L refers to layers per stage. \#E refers to input event length. Lat. refers to latency.}
  \centering
  \scriptsize
  \setlength{\tabcolsep}{1.4pt}
  \begin{tabular}{lrcccccccc}
    \toprule
    Model & \shortstack{Strides} & \#L & \#E & mAP$\uparrow$ & $\Delta$ & MFLOPS$\downarrow$ & $\Delta$ & \shortstack{Lat. ($\mu$s)$\downarrow$} & $\Delta$ \\
    \midrule
    \rowcolor{tabgroup}\multicolumn{10}{l}{\emph{Gen1}} \\
    SSLA-S & 8 & 2 & 50K & 0.339 & - & 0.096 & - & 6.84 & - \\
    \rowcolor{tabalt} SSLA-L & 8 & 2 & 50K & 0.392 & +0.053 & 0.667 & 6.95$\times$ & 24.70 & 3.61$\times$ \\
    + 1 stage & 8/16 & 2 & 50K & 0.359 & +0.020 & 0.116 & 1.21$\times$ & 7.50 & 1.10$\times$ \\
    \rowcolor{tabalt}+ 2 stages & 8/16/32 & 2 & 50K & 0.361 & +0.022 & 0.136 & 1.42$\times$ & 8.19 & 1.20$\times$ \\
    + 1 layer & 8 & 3 & 50K & 0.367 & +0.028 & 0.155 & 1.61$\times$ & 10.46 & 1.53$\times$ \\
    \rowcolor{tabalt}+ 2 layers & 8 & 4 & 50K & 0.384 & +0.045 & 0.215 & 2.24$\times$ & 14.23 & 2.08$\times$ \\
    + input & 8 & 2 & 500K & 0.419 & +0.080 & 0.072 & 0.75$\times$ & 5.79 & 0.85$\times$ \\
    \midrule
    \rowcolor{tabgroup}\multicolumn{10}{l}{\emph{DSEC-Detection}} \\
    SSLA-S & 8 & 2 & 0.2M& 0.272 & - & 0.133 & - & 8.31 & - \\
    \rowcolor{tabalt}SSLA-L & 8 & 2 & 0.2M& 0.323 & +0.051 & 0.926 & 6.96$\times$ & 31.45 & 3.78$\times$ \\
    + 1 stage & 8/16 & 2 & 0.2M& 0.318 & +0.046 & 0.173 & 1.30$\times$ & 9.82 & 1.18$\times$ \\
    \rowcolor{tabalt}+ 2 stages & 8/16/32 & 2 & 0.2M& 0.346 & +0.074 & 0.211 & 1.59$\times$ & 10.91 & 1.31$\times$ \\
    + 1 layer & 8 & 3 & 0.2M& 0.300 & +0.028 & 0.193 & 1.45$\times$ & 11.17 & 1.34$\times$ \\
    \rowcolor{tabalt}+ 2 layers & 8 & 4 & 0.2M& 0.325 & +0.053 & 0.253 & 1.90$\times$ & 14.05 & 1.69$\times$ \\
    + input & 8 & 2 & 2M & 0.310 & +0.038 & 0.064 & 0.48$\times$ & 5.06 & 0.61$\times$ \\
    \midrule
    \rowcolor{tabgroup}\multicolumn{10}{l}{\emph{PKU-DAVIS-SOD}} \\
    SSLA-S & 8 & 2 & 50K & 0.162 & - & 0.118 & - & 7.96 & - \\
    \rowcolor{tabalt}SSLA-L & 8 & 2 & 50K & 0.196 & +0.034 & 0.819 & 6.94$\times$ & 30.50 & 3.83$\times$ \\
    + 1 stage & 8/16 & 2 & 50K & 0.186 & +0.024 & 0.144 & 1.22$\times$ & 8.93 & 1.12$\times$ \\
    \rowcolor{tabalt}+ 2 stages & 8/16/32 & 2 & 50K & 0.194 & +0.032 & 0.169 & 1.43$\times$ & 9.75 & 1.22$\times$ \\
    + 1 layer & 8 & 3 & 50K & 0.181 & +0.019 & 0.190 & 1.61$\times$ & 12.26 & 1.54$\times$ \\
    \rowcolor{tabalt}+ 2 layers & 8 & 4 & 50K & 0.191 & +0.029 & 0.262 & 2.22$\times$ & 16.61 & 2.09$\times$ \\
    + input & 8 & 2 & 500K & 0.196 & +0.034 & 0.074 & 0.63$\times$ & 6.06 & 0.76$\times$ \\
    \bottomrule
  \end{tabular}
  \label{tab:ablation-sim}
\end{table}

\begin{figure*}[t]
  \centering

  \begin{tabular}{@{}*{5}{c@{\hspace{2pt}}}c@{}}
    \includegraphics[width=\dimexpr(\linewidth-10pt)/6\relax]{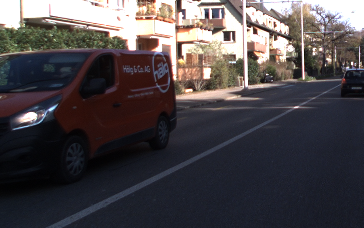}%
    \llap{\raisebox{3.7pt}[0pt][0pt]{\makebox[\dimexpr(\linewidth-10pt)/6\relax][l]{\hspace{2.3pt}\color{black}(a)}}}%
    \llap{\raisebox{4pt}[0pt][0pt]{\makebox[\dimexpr(\linewidth-10pt)/6\relax][l]{\hspace{2pt}\color{white}(a)}}} &
    \includegraphics[width=\dimexpr(\linewidth-10pt)/6\relax]{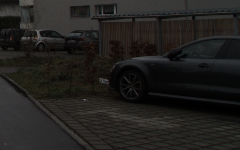}%
    \llap{\raisebox{3.7pt}[0pt][0pt]{\makebox[\dimexpr(\linewidth-10pt)/6\relax][l]{\hspace{2.3pt}\color{black}(b)}}}%
    \llap{\raisebox{4pt}[0pt][0pt]{\makebox[\dimexpr(\linewidth-10pt)/6\relax][l]{\hspace{2pt}\color{white}(b)}}} &
    \includegraphics[width=\dimexpr(\linewidth-10pt)/6\relax]{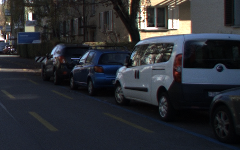}%
    \llap{\raisebox{3.7pt}[0pt][0pt]{\makebox[\dimexpr(\linewidth-10pt)/6\relax][l]{\hspace{2.3pt}\color{black}(c)}}}%
    \llap{\raisebox{4pt}[0pt][0pt]{\makebox[\dimexpr(\linewidth-10pt)/6\relax][l]{\hspace{2pt}\color{white}(c)}}} &
    \includegraphics[width=\dimexpr(\linewidth-10pt)/6\relax]{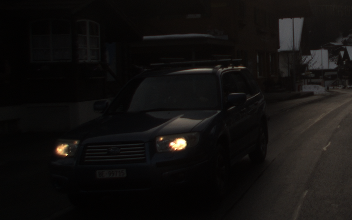}%
    \llap{\raisebox{3.7pt}[0pt][0pt]{\makebox[\dimexpr(\linewidth-10pt)/6\relax][l]{\hspace{2.3pt}\color{black}(d)}}}%
    \llap{\raisebox{4pt}[0pt][0pt]{\makebox[\dimexpr(\linewidth-10pt)/6\relax][l]{\hspace{2pt}\color{white}(d)}}} &
    \includegraphics[width=\dimexpr(\linewidth-10pt)/6\relax]{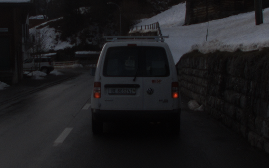}%
    \llap{\raisebox{3.7pt}[0pt][0pt]{\makebox[\dimexpr(\linewidth-10pt)/6\relax][l]{\hspace{2.3pt}\color{black}(e)}}}%
    \llap{\raisebox{4pt}[0pt][0pt]{\makebox[\dimexpr(\linewidth-10pt)/6\relax][l]{\hspace{2pt}\color{white}(e)}}} &
    \includegraphics[width=\dimexpr(\linewidth-10pt)/6\relax]{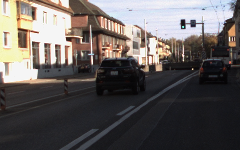}%
    \llap{\raisebox{3.7pt}[0pt][0pt]{\makebox[\dimexpr(\linewidth-10pt)/6\relax][l]{\hspace{2.3pt}\color{black}(f)}}}%
    \llap{\raisebox{4pt}[0pt][0pt]{\makebox[\dimexpr(\linewidth-10pt)/6\relax][l]{\hspace{2pt}\color{white}(f)}}} \\
    \includegraphics[width=\dimexpr(\linewidth-10pt)/6\relax]{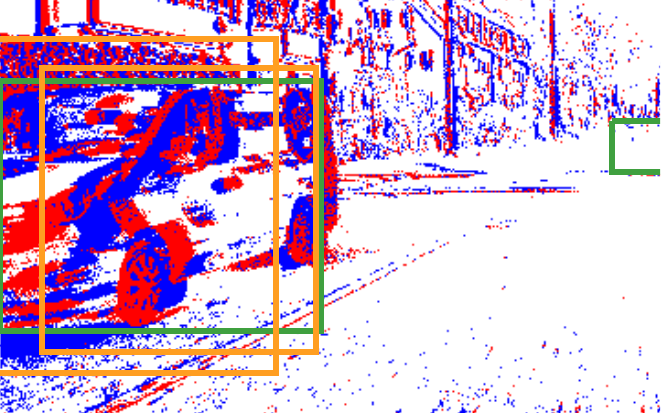} &
    \includegraphics[width=\dimexpr(\linewidth-10pt)/6\relax]{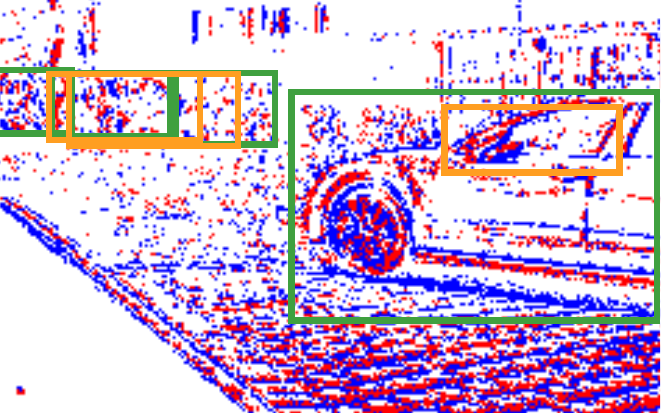} &
    \includegraphics[width=\dimexpr(\linewidth-10pt)/6\relax]{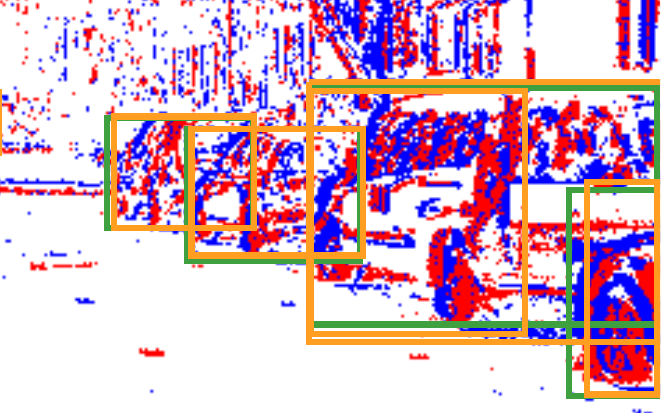} &
    \includegraphics[width=\dimexpr(\linewidth-10pt)/6\relax]{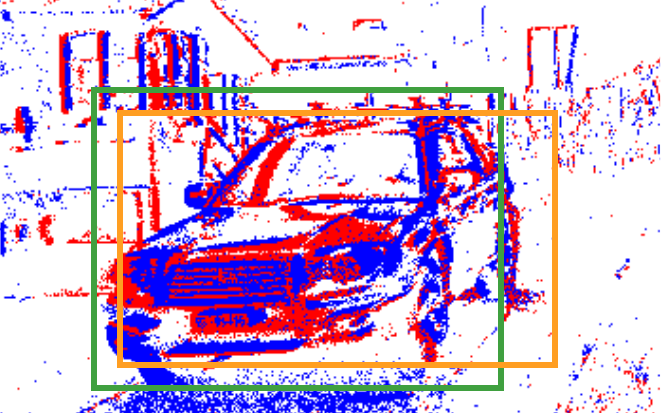} &
    \includegraphics[width=\dimexpr(\linewidth-10pt)/6\relax]{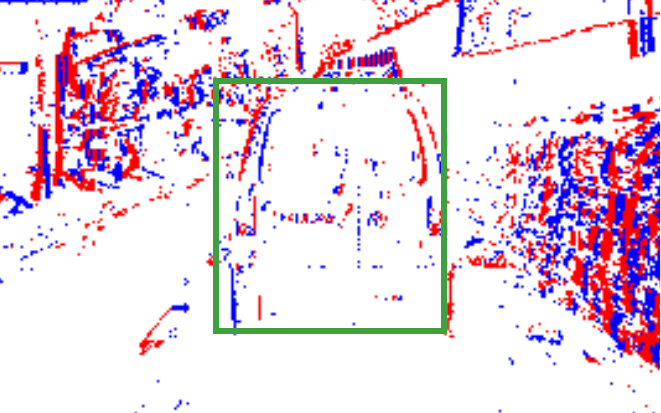} &
    \includegraphics[width=\dimexpr(\linewidth-10pt)/6\relax]{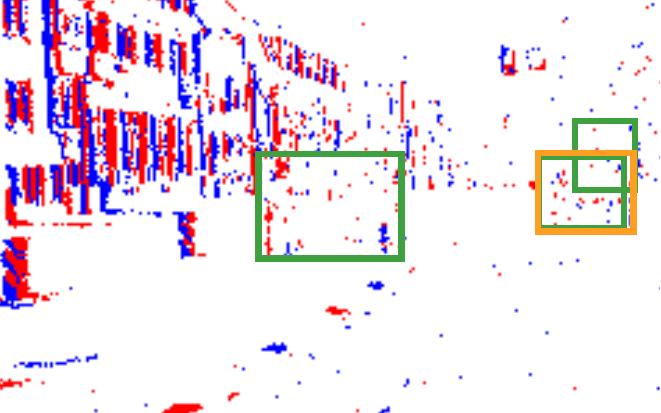} \\
    \includegraphics[width=\dimexpr(\linewidth-10pt)/6\relax]{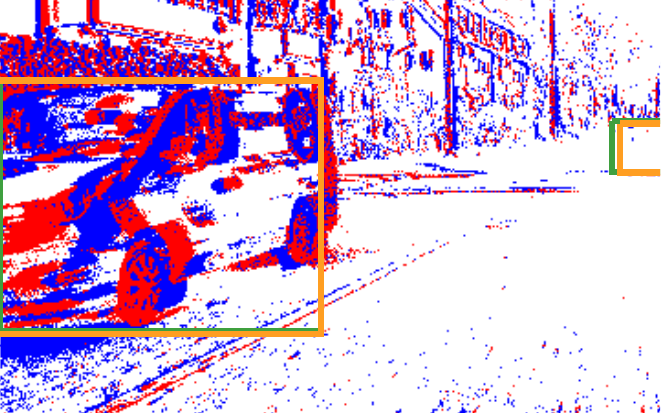} &
    \includegraphics[width=\dimexpr(\linewidth-10pt)/6\relax]{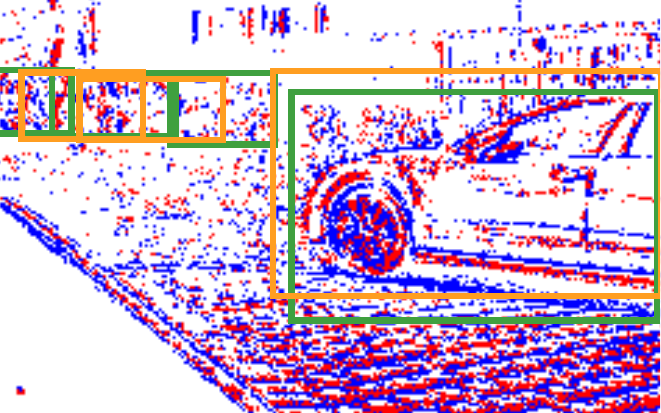} &
    \includegraphics[width=\dimexpr(\linewidth-10pt)/6\relax]{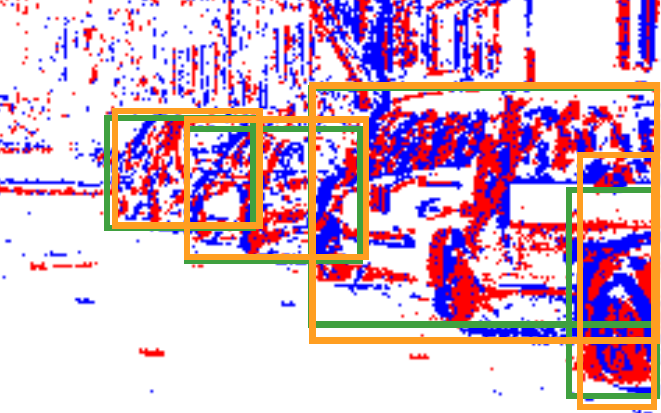} &
    \includegraphics[width=\dimexpr(\linewidth-10pt)/6\relax]{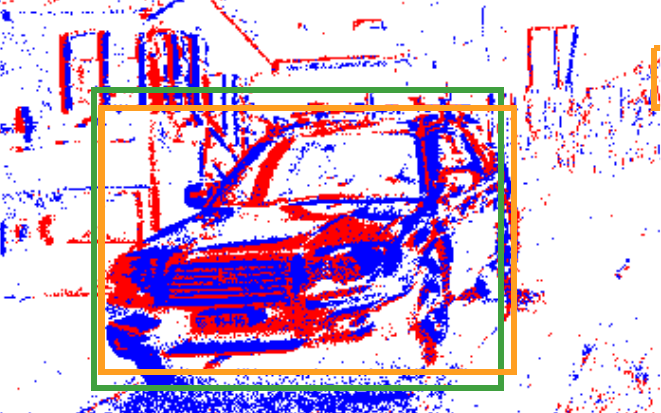} &
    \includegraphics[width=\dimexpr(\linewidth-10pt)/6\relax]{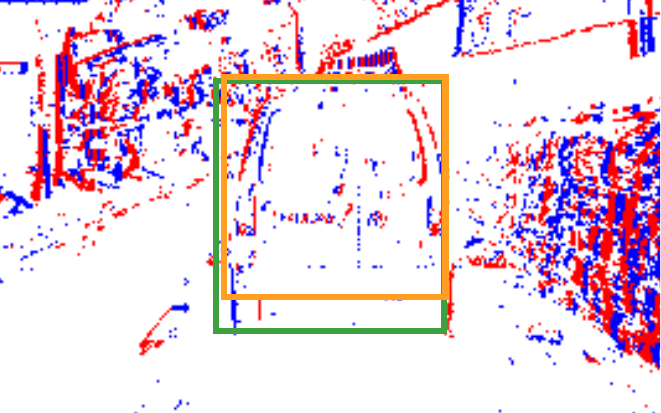} &
    \includegraphics[width=\dimexpr(\linewidth-10pt)/6\relax]{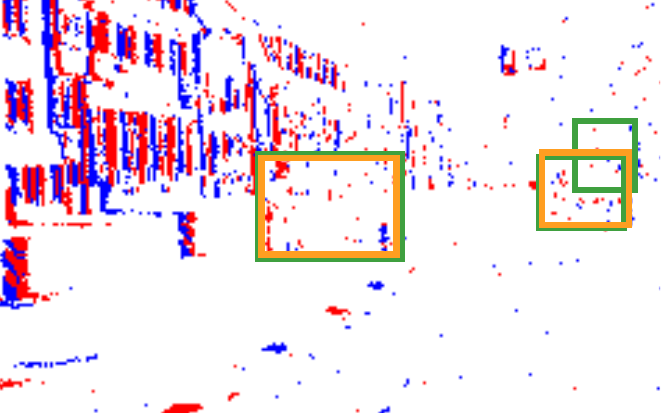}
  \end{tabular}
  \caption{\textbf{Qualitative results.} Each column shows a sample from DSEC-Detection. From top to bottom: RGB images, SSLA-L predictions (baseline), our predictions. Green boxes denote ground truth and orange boxes denote predictions. (a)-(d) show improved localization of large objects with larger strides. (e)-(f) show improved recall for objects with sparse events with longer temporal contexts.}
  \label{fig:qualitative-dsec}
\end{figure*}

\begin{table*}[htb]
  \caption{\textbf{Comparison with the state-of-the-art.} Latency is compared among EVANNs on the same CPU. We use the dense feedforward computational cost (FLOPS) for dense methods. The best asynchronous methods are marked as \best{green}.}
  \label{tab:sota}
  \centering
  \scriptsize
  \setlength{\tabcolsep}{2.1pt}
  \begin{tabular}{lcccccccccccc}
    \toprule
    \multirow{2}{*}{Method} & \multicolumn{4}{c}{Gen1} & \multicolumn{4}{c}{DSEC-Detection} & \multicolumn{4}{c}{PKU-DAVIS-SOD} \\
    \cmidrule(lr){2-5} \cmidrule(lr){6-9} \cmidrule(lr){10-13}
     & mAP$\uparrow$ & AP$_{50}\uparrow$ & MFLOPS$\downarrow$ & Latency\ ($\mu$s)$\downarrow$ & mAP$\uparrow$ & AP$_{50}\uparrow$ & MFLOPS$\downarrow$ & Latency \ ($\mu$s)$\downarrow$ & mAP$\uparrow$ & AP$_{50}\uparrow$ & MFLOPS$\downarrow$ & Latency\ ($\mu$s)$\downarrow$ \\
    \midrule
    \rowcolor{tabgroup}\multicolumn{13}{l}{\emph{Dense methods}} \\
    RVT-B \cite{gehrig2023recurrent} & 0.472 & -- & $10595$ & -- & 0.384 & 0.587 & $43945$ & -- & 0.256 & 0.503 & $13232$ & -- \\
    \rowcolor{tabalt}SAST \cite{peng2024scene} & 0.479 & -- & $10673$ & -- & 0.381 & 0.601 & $44239$ & -- & 0.245 & 0.487 & $13329$ & -- \\
    S5-ViT-B \cite{zubic2024state} & 0.474 & -- & $11637$ & -- & 0.380 & 0.552 & $47851$ & -- & 0.232 & 0.466 & $14521$ & -- \\
    \rowcolor{tabalt}SMamba \cite{yang2025smamba} & 0.504 & -- & $9729$ & -- & -- & -- & -- & -- & 0.271 & 0.530 & $12049$ & -- \\
    EventPillars~\cite{fan2025eventpillars} & 0.531 & -- & -- & -- & -- & -- & -- & -- & -- & -- & -- & -- \\
    \rowcolor{tabalt}EvRT-DETR-B \cite{torbunov2025evrt} & 0.527 & 0.820 & $47864$ & -- & -- & -- & -- & -- & -- & -- & -- & -- \\
    SATE \cite{zhu2026rethinking} & 0.527 & 0.817 & $77807$ & -- & -- & -- & -- & -- & -- & -- & -- & -- \\
    \midrule
    \rowcolor{tabgroup} \multicolumn{13}{l}{\emph{EVANNs}} \\
    DAGr-S \cite{gehrig2024low} & 0.236 & 0.479 & 3.666\,\std{2.302} & 180.31\,\std{108.54} & 0.165 & 0.342 & 5.993\,\std{3.167} & 290.99\,\std{127.01} & 0.138 & 0.312 & 6.968\,\std{2.382} & 320.35\,\std{94.59} \\
    \rowcolor{tabalt}DAGr-L \cite{gehrig2024low} & 0.266 & 0.520 & 13.504\,\std{8.521} & 643.36\,\std{397.20} & 0.180 & 0.365 & 22.275\,\std{11.896} & 1017.05\,\std{474.34} & 0.156 & 0.340 & 25.785\,\std{8.999} & 1127.89\,\std{348.95} \\
    FARSE-CNN \cite{santambrogio2024farse} & 0.055 & 0.168 & 0.180\,\std{0.006} & 9.01\,\std{0.28} & 0.021 & 0.071 & 0.182\,\std{0.007} & 9.60\,\std{0.53} & 0.019 & 0.063 & 0.197\,\std{0.006} & 10.09\,\std{0.32} \\
    \rowcolor{tabalt}SSLA-S \cite{hao2026low} & 0.339 & 0.634 & 0.096\,\std{0.007} & 6.84\,\std{0.35} & 0.272 & 0.557 & 0.133\,\std{0.029} & 8.31\,\std{1.52} & 0.162 & 0.375 & 0.118\,\std{0.008} & 7.96\,\std{0.46} \\
    SSLA-L \cite{hao2026low} & 0.392 & 0.698 & 0.667\,\std{0.050} & 24.70\,\std{1.67} & 0.323 & 0.616 & 0.926\,\std{0.205} & 31.45\,\std{6.40} & 0.196 & 0.426 & 0.819\,\std{0.056} & 30.50\,\std{1.98} \\
    \midrule
    \rowcolor{tabalt}\textsc{Eva}-SSLA+ (Ours) & \best{0.466} & \best{0.779} & 0.184\,\std{0.005} & 12.83\,\std{0.30} & \best{0.387} & \best{0.663} & 0.144\,\std{0.010} & 8.90\,\std{0.63} & \best{0.229} & \best{0.476} & 0.190\,\std{0.002} & 13.50\,\std{0.21} \\
    \bottomrule
  \end{tabular}
\end{table*}

Following our recommendations, we improve previous SOTA method, SSLA-Det \cite{hao2026low} by expanding its architectural and temporal context while keeping its asynchronous operator unchanged.
We present \textsc{Eva}-SSLA+ which uses 6 stages, 4 layers per stage, and 10 times as many input events as the baseline.
We compare it with previous asynchronous baselines for accuracy and efficiency.
We also include dense methods as reference, reporting their dense computational cost following previous works \cite{hao2026low, gehrig2024low}.
As shown in \cref{tab:sota}, our model achieves asynchronous SOTA accuracy, with 0.466 mAP on Gen1, 0.229 mAP on PKU-DAVIS-SOD, and 0.387 mAP on DSEC-Detection.
Compared with the previous best model SSLA-L, it narrows the gap with dense SOTA by 53\% ($>$40\%) on Gen1 (ours 0.065 vs. baseline 0.139), and 44\% ($>$40\%) on PKU-DAVIS-SOD (ours 0.042 vs. baseline 0.075).
On DSEC-Detection, it achieves accuracy competitive with the dense methods, while the previous best lags behind by 0.061 mAP, narrowing the gap by 100\% ($>$40\%).
The FLOPS is $>$3$\times$ lower than SSLA-L on these datasets.

\Cref{tab:ablation-sim} ablates each adjustment independently relative to the SSLA-S baseline, making its accuracy gain and per-event latency cost explicit. 
Extended results are provided in Supplementary \cref{tab:ablation}.
Adding two stages or increasing layers per stage from 2 to 4 improves accuracy by providing larger spatial context.
Extending the input ten-fold yields mAP gains of 0.080, 0.038, and 0.034, respectively.
Compared with SSLA-L, which scales width, the applied changes improve accuracy with less trade-off of latency.

Qualitative results in \Cref{fig:qualitative-dsec} show that our model better covers the large objects in (a)-(d) and detects the objects with sparse events in (e)-(f), thanks to larger spatio-temporal context.
More examples from Gen1 and PKU-DAVIS-SOD are provided in Supplementary \cref{sec:supp-qualitative}.

\section{Conclusion}
\label{sec:conclusion}

We present \openeva, a library and benchmark for EVANNs that standardizes accuracy evaluation, and enables direct comparison of latency using C++ recurrent implementations on the same CPU.
This establishes a shared basis for a fair comparison of existing methods and for studying the effects of their asynchronous operators from other designs.
Our results show that much of the accuracy gap between existing EVANNs stems from the spatio-temporal context, with spatial context from architecture and temporal context from input, while operator affects consistently on efficiency.
Applying this finding through additional spatial aggregation and longer event context, \textsc{Eva}-SSLA+ substantially improves accuracy at lower per-event latency compared with the previous SOTA.

\paragraph{Limitation} 
Adding a new method to \openeva\ currently requires providing both its PyTorch and C++ implementations.
This supports evaluating accuracy and actual per-event latency within the same framework, but introduces additional integration effort. 
Automating the conversion from PyTorch to C++ would further simplify the benchmark.
\section*{LLM Usage Statement}


Claude Code is used to help implement the project code.
The authors have carefully reviewed, checked and revised all the codes contributed by LLMs to confirm their correctness and faithfulness.
ChatGPT is used to improve the paper writing and give feedback as potential reviewers to improve the paper.
All the citations are manually added without the involvement of LLMs.
All the scientific discoveries, including the idea, the experiment design and analysis, and conclusions are original from the authors.
\section*{Acknowledgement}

This work was supported by the National Key R\&D Program (No. 2025YFC2423800), the State Key Laboratory of Precision Measurement Technology and Instruments (2025PMTI03), the European Union’s Horizon Europe Research and Innovation Programme under grant agreement No. 101120732 (AUTOASSESS) and the European Research Council (ERC) under grant agreement No. 864042 (AGILEFLIGHT).
{
\small
\bibliographystyle{ieeenat_fullname}
\bibliography{main}
}


\clearpage
\setcounter{page}{1}
\setcounter{section}{0}
\setcounter{table}{0}
\setcounter{figure}{0}
\renewcommand{\thesection}{S\arabic{section}}
\renewcommand{\thetable}{S\arabic{table}}
\renewcommand{\thefigure}{S\arabic{figure}}
\renewcommand{\theHsection}{supp.\arabic{section}}
\renewcommand{\theHtable}{supp.\arabic{table}}
\renewcommand{\theHfigure}{supp.\arabic{figure}}
\maketitlesupplementary

\section{Additional EVANN Details}
\label{sec:supp-evanns}

In this section, we specify the details of the EVANNs and their local update rules.

\subsection{Graph-based methods}

SlideGCN and AEGNN build a radius graph on events \cite{li2021graph,schaefer2022aegnn}.
An event $e_i=(x_i,y_i,t_i,p_i)$ becomes a node with initial feature $p_i$ and spatio-temporal position $\mathbf{z}_i=(x_i,y_i,\beta t_i)$, where $\beta$ scales time relative to space.
Two nodes are connected when $\|\mathbf{z}_i-\mathbf{z}_j\|_2\leq r$.
The edges are undirected that inserting a new event makes its feature available to its existing neighbors as well as making their features available to it.
Graph convolution aggregates messages by
\begin{equation}
 \mathbf{f}^{\ell+1}_i=\phi\!\left(W_0\mathbf{f}^{\ell}_i+
 \operatorname{Agg}_{j\in\mathcal{N}(i)}
 W(\mathbf{u}_{ij})\mathbf{f}^{\ell}_j\right),
\end{equation}
where $\mathcal{N}(i)$ is the set of neighbors, $\mathbf{u}_{ij}$ is the normalized relative coordinates of node $i$ and $j$, $W(\mathbf{u}_{ij})$ is the spline convolution weight \cite{fey2018splinecnn} and $\operatorname{Agg}$ denotes the layer's message reduction.
The model maintains a graph of existing events for recurrent inference.
When a new event arrives, the new node of this event is inserted, forming new edges based on the distance with existing nodes.
In deeper layers, the features from graph convolution are updated incrementally, updating only the features of the subgraph that is affected by the new node.
Nodes outside this subgraph reuse their old activations.
This operator for AEGNN and SlideGCN in the controlled study is undirected graph convolution.
We denote the model for controlled study as \textsc{Eva}-Graph.

DAGr uses a directed event graph \cite{gehrig2024low}.
With $\mathbf{z}_i=(x_i/W,y_i/H,\beta t_i)$, its initial graph contains an edge $j\rightarrow i$ when
\begin{equation}
 \|\mathbf{z}_i-\mathbf{z}_j\|_\infty<r
 \quad\text{and}\quad t_j<t_i.
\end{equation}
It also uses spline convolution to aggregate message between nodes \cite{fey2018splinecnn}, and maintain the graph of existing events for recurrent inference.
When a new event arrives, it inserts this event as a new node.
Since directed graph is used for causal information propagation, the new node does not update the features back to an existing node in the initial graph, making the update in deeper layers sparser.
DAGr also evaluates spline kernels through lookup tables at discrete relative positions, avoiding repeated spline interpolation during recurrent inference.
This operator is used as directed graph convolution in the controlled study for \textsc{Eva}-DAGr.

\subsection{Convolution-based methods}

AsyNet uses sparse convolution on the submanifold of events \cite{messikommer2020event}.
Denote the positions with events as $\mathcal{A}$, the sparse convolution is conducted as
\begin{equation}
\mathbf{f}^{\ell+1}\left(\mathbf{u}\right)=\phi\left(\mathbf{b}_{\ell}+\sum_{\substack{\mathbf{k}\in\mathcal{K}\\\mathbf{u}+\mathbf{k}\in\mathcal{A}}}
 W_{\ell}(\mathbf{k})\mathbf{f}^{\ell}(\mathbf{u}+\mathbf{k})\right),
\end{equation}
where $\mathbf{u}\in\mathcal{A}$, $\mathcal{K}$ contains the kernel offsets, $\mathbf{f}^{\ell}$ is the input features, $W_{\ell}$ and $\mathbf{b}_{\ell}$ are weights and bias, and $\phi$ is the activation function.
The model maintains intermediate features of each layer.
For each new event, it changes the inputs of the first layer at its position $\textbf{x}_i$, and the changes are propagated through layers with the expansion of the receptive field.
Since the convolution is sparsely activated on the event submanifold, only the activations on the submanifold needs to be updated.
The positions outside of the submanifold are kept as zero.
We use this sparse convolution in the controlled study for \textsc{Eva}-AsyNet.

FARSE-CNN introduces LSTM cells into submanifold convolution for event-by-event processing \cite{santambrogio2024farse}.
One layer of the model maintains LSTM cells with independent hidden and cell states $\mathbf{h}_{\mathbf{u}}$ and $\mathbf{c}_{\mathbf{u}}$ at each position $\mathbf{u}$, and the LSTM cells share weights.
The states of the layer are updated with submanifold convolution.
For a new event at $\mathbf{x}_i$ with feature $\mathbf{f}_i$, the cells whose receptive fields contain $\mathbf{x}_i$ are updated as
\begin{equation}
 \mathcal{C}_i=\{\mathbf{u}\mid\mathbf{x}_i-\mathbf{u}\in\mathcal{K}\}.
\end{equation}
\begin{equation}
 (\mathbf{h}_{\mathbf{u}}',\mathbf{c}_{\mathbf{u}}')
 =\operatorname{LSTM}\!\left(W_{\mathbf{x}_i-\mathbf{u}}\mathbf{f}_i,
 \mathbf{h}_{\mathbf{u}},\mathbf{c}_{\mathbf{u}}\right),
 \quad \mathbf{u}\in\mathcal{C}_i,
\end{equation}
where $\mathcal{K}$ is the set of the kernel offsets and $W_{\mathbf{x}_i-\mathbf{u}}$ is the convolution weights.
After the update, the layer outputs one new event with feature $\mathbf{h}_{\mathbf{x}_i}'$ and same $x_i, y_i. t_i$.
Other LSTM cells are kept unchanged with their old states.
We use submanifold convolution in the controlled study for \textsc{Eva}-FARSE.

\subsection{SSM-based methods}
SSLA-Det uses SSMs for parallel training and recurrent inference \cite{hao2026low}.
It maintains independent states over overlapping spatial patches, and sparsely activates a small set of states to reduce computational cost.
For each new input event at $\mathbf{x}_i$, only patches covering that location are activated as
\begin{equation}
 \mathcal{K}_i=\{k\mid\mathbf{x}_i\in\mathcal{R}_k\},\qquad
 \mathbf{u}_{i,k}=W^{\mathrm{in}}_{\boldsymbol\delta_{i,k}}\mathbf{f}_i,
\end{equation}
where $\mathcal{R}_k$ is patch $k$'s support and $\boldsymbol\delta_{i,k}$ is the event's position relative to that patch.
The activated states are updated with
\begin{align}
 \mathbf{g}_{i,k}&=\sigma(W_g\mathbf{u}_{i,k}),\\
 \mathbf{S}_{i,k}&=\mathbf{g}_{i,k}\odot\mathbf{S}_{i-1,k}
                    +W_v\mathbf{u}_{i,k},\\
 \mathbf{o}_{i,k}&=W_o\bigl((W_q\mathbf{u}_{i,k})\odot\mathbf{S}_{i,k}\bigr),
 \qquad k\in\mathcal{K}_i,
\end{align}
and other inactivated patches keep their states unchanged.
The input event gathers the outputs from each activated patch as
\begin{equation}
\mathbf{f}'_i=\sum_{k\in\mathcal{K}_i}W^{\mathrm{out}}_{\boldsymbol\delta_{i,k}}\mathbf{o}_{i,k}.
\end{equation}
The output of the layer is also one event with new feature $\mathbf{f}'_i$ and unchanged $x_i, y_i, t_i$.

\emph{One SSLA layer performs two spatial aggregations.}
First, one patch is updated by events from different locations within its support.
Second, the output of an event gathers the output from all the activated patches.
These are event-to-patch and patch-to-event aggregation, respectively.
Take a $3\times3$ patch as example, one layer of SSLA can connect locations within a $5\times5$ spatial support, same as a 2 layers of $3\times3$ convolution.
Therefore, we use one layer of SSLA for two spatial aggregations, and two layers for four spatial aggregations in the controlled study.
For other operators, one layers is equal to one spatial aggregation.
We use this as the SSM operator in the controlled study for \textsc{Eva}-SSLA.

\section{Dataset Details}
\label{sec:supp-data}

In this section we provide descriptions to the datasets used for the experiments.

\paragraph{Gen1}
Gen1 is a large-scale event-based object detection benchmark for automotive scenarios, recorded by an ATIS event camera with a resolution of 304$\times$240 \cite{de2020large}.
It contains more than 39 hours of recordings, with 228,123 car and 27,658 pedestrian bounding boxes annotated at 1 to 4 Hz.
It has 1460 training, 429 validation, and 470 test records officially, and we use this split in our experiments.

\paragraph{N-Caltech101 Detection}
N-Caltech101 Detection is an event-based object detection dataset introduced by \cite{gehrig2024low} by adapting the N-Caltech101 classification dataset.
N-Caltech101 was created from the Caltech101 image dataset by displaying each image on a monitor and recording it with an ATIS event camera \cite{orchard2015converting}.
Each image was resized to fit a 240$\times$180 viewing area while preserving its aspect ratio, and recorded during three camera rotations over approximately 300 ms.
The class label comes from the original Caltech101 image category.
Caltech101 also provides a bounding box for the object in each image, and N-Caltech101 Detection uses these boxes and category labels as targets, giving one labeled box per event recording.
We use the official split from \cite{gehrig2024low}, which contains 100 object classes and provides 6559 training, 777 validation, and 906 test recordings in our experiments.

\paragraph{DSEC-Detection}
DSEC-Detection is a stereo RGB-event dataset for event-based object detection with driving scenarios \cite{gehrig2021dsec}, recorded by a Prophesee Gen3 event cameras at 640$\times$480 resolution and a synchronized RGB camera.
It provides annotations for 60 driving sequences with 70379 annotated images and 390118 boxes.
We use the left event camera view and the official split from \cite{gehrig2024low} with 41 training sequences, 6 validation sequences, and 13 test sequences in our experiments.

\paragraph{PKU-DAVIS-SOD}
PKU-DAVIS-SOD is an event-based object detection dataset with 220 traffic sequences recorded by a DAVIS346 camera at 346$\times$260 resolution \cite{li2023sodformer}.
The dataset covers normal illumination as well as challenging scenarios, including low light and fast motion.
The dataset is manually annotated at 25 Hz, containing 276K annotated timestamps and 1080.1K boxes.
The official split contains 132 training, 44 validation, and 44 test sequences and we use this split in our experiments.

\paragraph{Preprocessing}
For each dataset, we do preprocessing to the annotations following previous practice.
On Gen1, we clip bounding boxes to the 304$\times$240 sensor resolution and use the official Gen1 dataset filter, removing the boxes with a diagonal less than 30 pixels or with any side less than 10 pixels in all the splits \cite{de2020large}.
During training, we also remove boxes wider than 9/10 of the sensor width following the practice of previous works \cite{gehrig2023recurrent}.
On N-Caltech101, We clip them to the 240$\times$180 sensor resolution.
No minimum-side or minimum-diagonal filter is applied.
On DSEC-Detection, we clip bounding boxes to the top 640$\times$430 area of the sensor resolution, and remove bounding boxes with diagonal less than 30 pixels or with any side less than 20 pixels following previous work \cite{gehrig2024low}.
On PKU-DAVIS-SOD, we clip bounding boxes to the 346$\times$260 sensor resolution and remove boxes with nonpositive width or height.

\section{Detailed Design of \openeva}
\label{sec:supp-openeva}

This section specifies the detailed designs of our \openeva\ library.

\subsection{C++ recurrent implementation details}
\label{sec:supp-cpp}

PyTorch models process batches of event sequences for training and accuracy evaluation.
During recurrent inference, events are processed individually at high frequency, and running these updates directly in PyTorch involves additional Python interpreter latency.
We therefore implement recurrent inference in C++ to reduce this overhead when measuring per-event CPU latency.

The two implementations use the same neural network architecture and weights.
To load the weights from the pretrained PyTorch model to the C++ model, we design the library by implementing each parameter in the C++ model with the same name as its PyTorch counterpart.
The C++ model reads the PyTorch checkpoint, building the corresponding C++ model and importing its layer settings, weights, and normalization statistics automatically, which simplifies the library.

The C++ implementation covers event preprocessing, backbone layers, detection head, and postprocessing decoding, so the output can be directly compared in the detection pipeline.
We implement an identification check to make sure that the PyTorch and C++ implementations give the same outputs.
For this check, we use input sequences of lengths $1,2,5,10,20,50,\ldots, 5\times 10^4$.
For each new sequence length, PyTorch model processes the full sequence, while C++ processes only the newly added events without resetting its intermediate state.
The check evaluates both intermediate outputs and final results.
For the former, it calculates the maximum absolute difference between the detection outputs from two implementations before confidence filtering and non-maximum suppression (NMS) at every sequence length.
For the latter, both outputs are passed to the same Python postprocessing function for confidence filtering and NMS, and the resulting detection counts, boxes, classes, and scores are compared.
The maximum absolute output difference is below $10^{-4}$ in all tested cases for every model, within floating-point rounding error.
This guarantees the numerical identification of our C++ and PyTorch implementation.

\subsection{Evaluation details}
\label{sec:supp-eval}

Following previous work \cite{hao2026low, gehrig2024low}, we evaluate accuracy at timestamps with ground truth annotations.
Decoded predictions and targets are accumulated over the test partition and evaluated following the COCO detection protocol \cite{lin2014microsoft}.
In addition to mAP over IoU thresholds $0.50,0.55,\ldots,0.95$ (COCO mAP), we also report AP$_{50}$, AP$_{75}$, and AP for small (AP$_s$), medium (AP$_m$), and large (AP$_l$) objects.
The latter use the COCO area thresholds of $32^2$ and $96^2$ pixels in the evaluation coordinate system.
Confidence filtering and class-wise NMS are applied by the model's decoder before metric accumulation.
We use confidence threshold 0.01 and NMS threshold 0.65 for all the methods.

For the per-event update latency, we use the first ten samples from the test set, using a fixed random seed 2026.
This guarantees that all the models are evaluated on the same data.
For each sample, the model is reset before timing, and then process the sample sequentially.
We report their means and sample standard deviations over the ten samples.
The timed runtime call includes event preprocessing, the recurrent C++ loop, and retrieval of the final head output.
Data loading, runtime construction, and reset occur before timin.
All methods are measured on one core of the same AMD EPYC 9654 CPU.

For MACs and FLOPS, we measure the operation counts from the operators executed by the recurrent C++ implementation following the common practice \cite{beck2026tiled}.
One scalar multiply and accumulate counts as one MAC and two FLOPs.
Other element-wise addition, subtraction, multiplication, and division count as one FLOP per element.
Therefore, FLOPS include twice the MAC count plus the counted arithmetic in bias additions, activations, normalization, recurrent updates, and box decoding.
We assign one FLOP per scalar evaluation of the exponential, sigmoid, tanh, and ReLU functions, and two FLOPS for SiLU and ELU.
Layer normalization over $C$ features is counted as $8C+3$ FLOPs.

\section{Detailed Experimental Settings}

\subsection{Faithful benchmarking}
\label{sec:supp-faithful}

This experiment targets a faithful benchmarking of existing methods within a shared evaluation protocol.
Therefore, we maintain the neural network architecture and detection head of each method.
On Gen1, N-Caltech101, and PKU-DAVIS-SOD, we use input of 50K events before the timestamp of the label following the practice in \cite{gehrig2024low}.
On DSEC-Detection, we use input of 200K events before the label following the practice in \cite{hao2026low}.
An exception is AEGNN, which takes 250K events and conducts a temporal downsample that keeps every tenth event on all the datasets \cite{schaefer2022aegnn}

We train for 100K steps with AdamW and batch size 32.
The initial learning rate is $10^{-4}$ for AsyNet and $10^{-3}$ for the other methods.
After 2K warmup steps, cosine decay reduces the learning rate to 5\% of its initial value.
We use exponential model average (EMA) \cite{izmailov2018averaging} with decay 0.9999 and random seed 2026.

\subsection{Data augmentations}
\label{sec:supp-control}

On the Gen1, DSEC-Detection and PKU-DAVIS-SOD datasets, we use horizontal flipping with probability 0.5, random cropping to 75\% of the full resolution with probability 0.2, random translation by up to 10\% of the full resolution and  and random dropout of events with the keep ratio sampled from $\mathcal {U}(0.8, 1.0)$ following the implementations in \cite{gehrig2024low}.
On N-Caltech101, we use the same transforms without horizontal flipping.
Both the faithful benchmark and controlled study use the same kind of data augmentation to investigate the architectural, operator, and contextual effects.

\begin{figure*}[t]
\centering
\setlength{\tabcolsep}{2pt}
\newcommand{\sonepanel}[1]{%
  \includegraphics[width=.24\textwidth]{figures/data/figs1/#1.png}%
}
\begin{tabular}{cccc}
\sonepanel{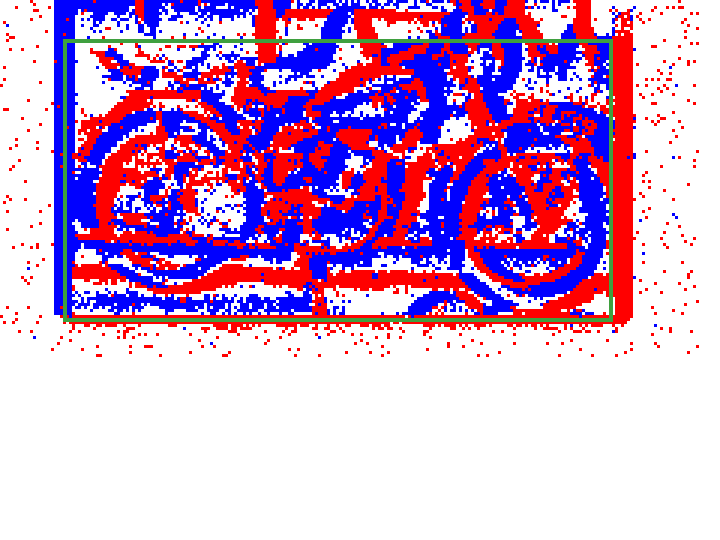} & \sonepanel{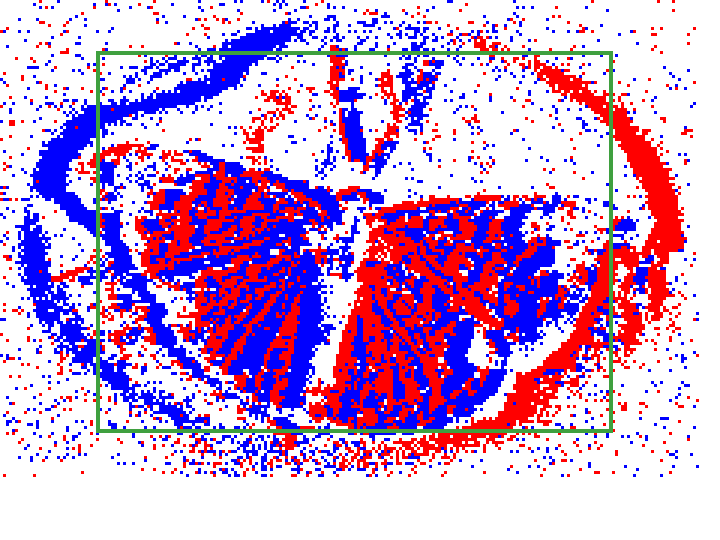} & \sonepanel{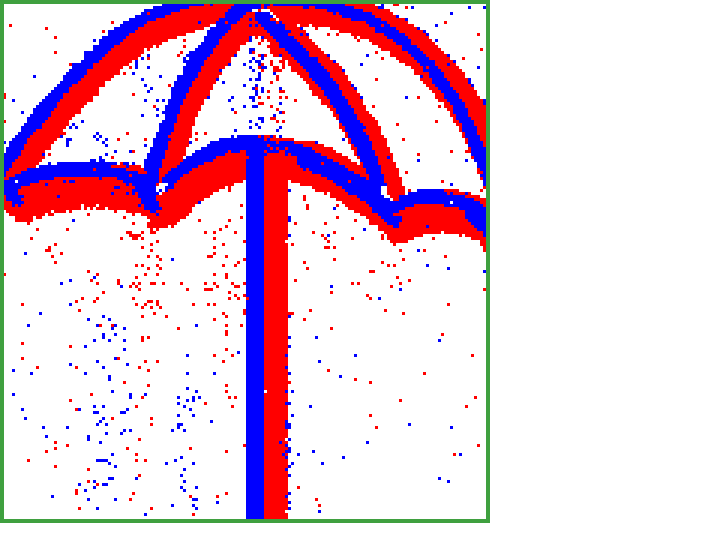} & \sonepanel{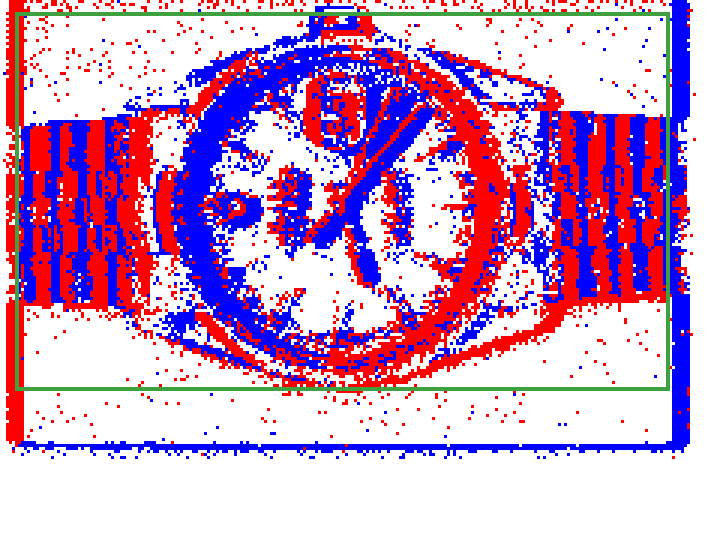} \\[4pt]
\sonepanel{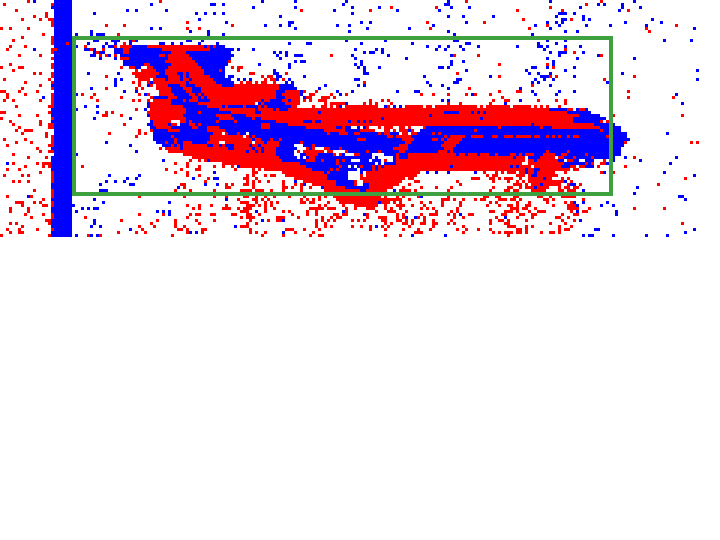} & \sonepanel{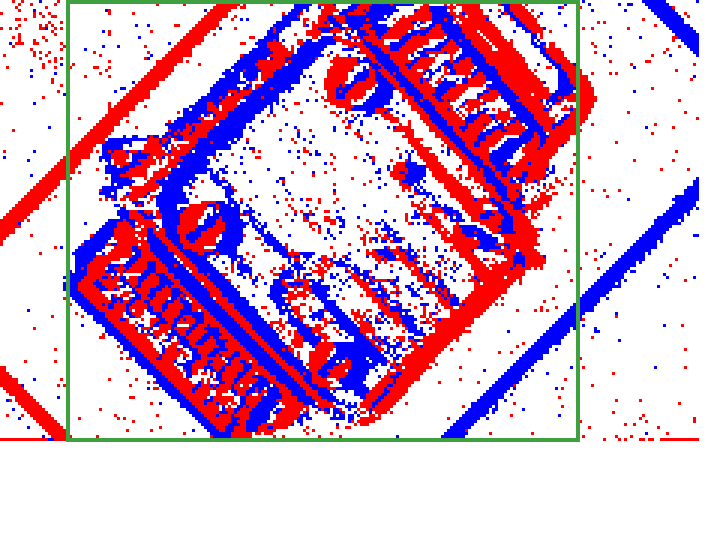} & \sonepanel{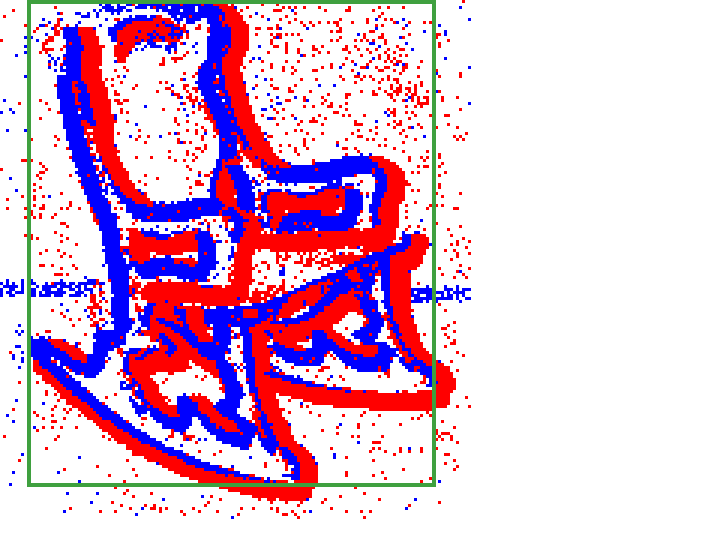} & \sonepanel{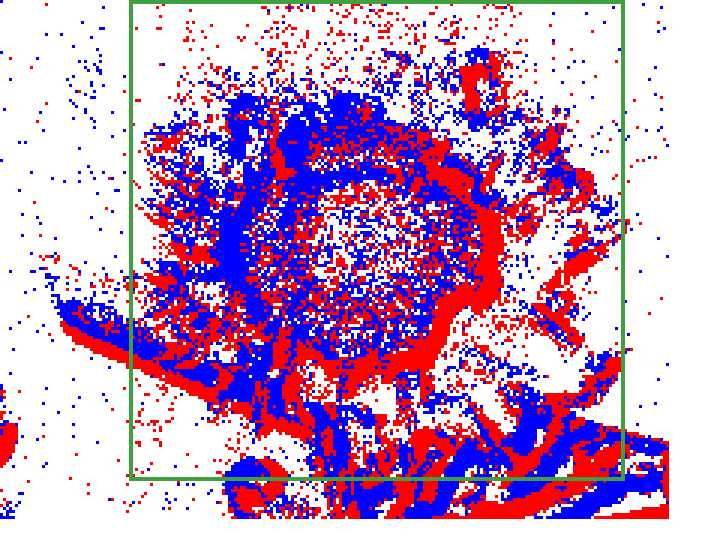} \\[4pt]
\sonepanel{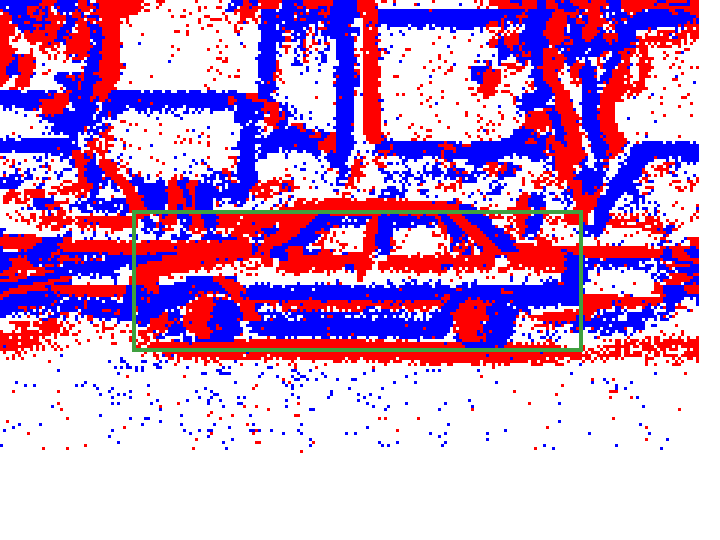} & \sonepanel{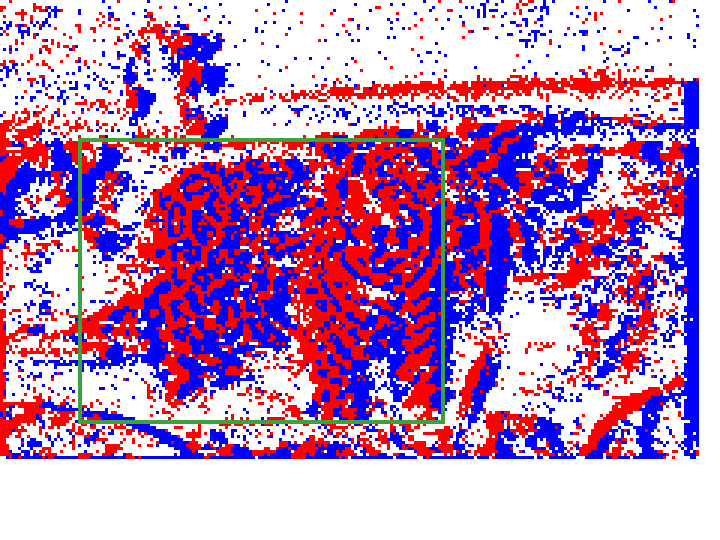} & \sonepanel{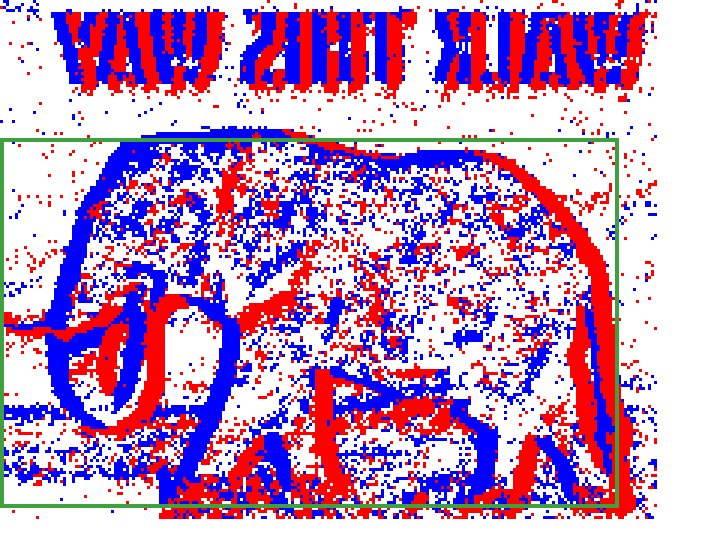} & \sonepanel{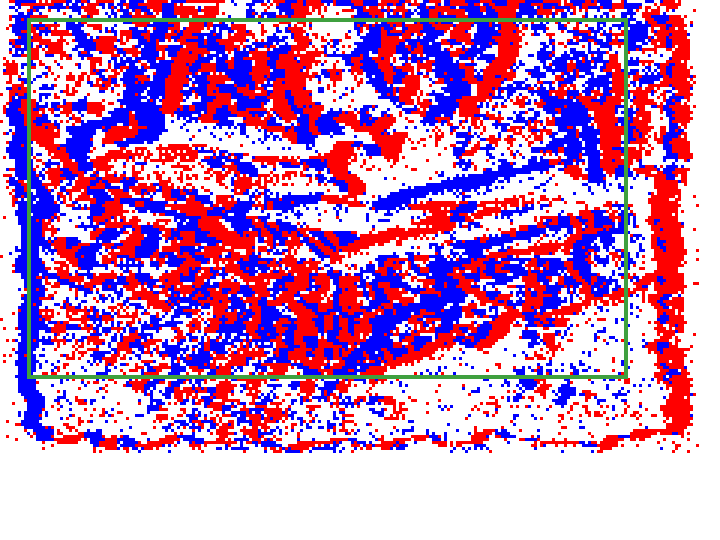} \\
\end{tabular}
\caption{\textbf{N-Caltech101 Detection examples} The examples illustrate the samples with single and large objects in this dataset.}
\label{fig:ncaltech}
\end{figure*}

\section{Additional Experimental Results}
\label{sec:supp-results}

\subsection{Reevaluation with the original AP metrics}
\label{sec:supp-original-ap}

To show the faithfulness of our benchmarking of existing methods, we reevaluate our retrained models using their original evaluation protocols.
AsyNet and FARSE-CNN use AP at IoU 0.5 with every-point and eleven-point interpolation, respectively.
AEGNN and SlideGCN use averaged AP over IoU thresholds $0.0,0.1,\ldots,1.0$ within each sample and then across samples.
DAGr uses COCO mAP on Gen1 and AP$_{50}$ on N-Caltech101, and SSLA-Det uses COCO mAP.
Following the original evaluation of DAGr \cite{gehrig2024low}, a different bounding box filter is used, removing boxes with diagonal less than 30 pixels or any side less than 20 pixels.

\cref{tab:faith} compares our reevaluation results with the published scores.
On Gen1, AsyNet, SlideGCN, AEGNN, FARSE-CNN, and SSLA-Det exceed the published scores under their metrics.
On N-Caltech101, AsyNet and SlideGCN exceed the published scores, AEGNN matches its reported value, and SSLA-L is 0.013 below its published COCO mAP slightly.
These results show that our implementations are faithful reproduces of these methods.
The large divergence of accuracy from the same model under difference metrics also suggest the importance of the unification of evaluation protocol.

\begin{table}[htb]
  \caption{\textbf{Original AP comparisons on Gen1 and N-Caltech101.}
  Published scores are from AsyNet~\cite{messikommer2020event}, AEGNN~\cite{schaefer2022aegnn}, FARSE-CNN~\cite{santambrogio2024farse}, DAGr~\cite{gehrig2024low}, and SSLA-Det~\cite{hao2026low}.
  SlideGCN denotes the NVS-S detector evaluated by AEGNN.}
  \label{tab:faith}
  \centering
  \small
  \setlength{\tabcolsep}{5.6pt}
  \begin{tabular}{llcc}
    \toprule
    Method & AP metric & Published & \openeva \\
    \midrule
    \rowcolor{tabgroup}\multicolumn{4}{l}{\emph{Gen1}} \\
    AsyNet & AP$_{50}$ & 0.129 & 0.339 \\
    \rowcolor{tabalt}SlideGCN & AP$_{0.0:0.1:1.0}$ & 0.086 & 0.281 \\
    AEGNN & AP$_{0.0:0.1:1.0}$ & 0.163 & 0.369 \\
    \rowcolor{tabalt}FARSE-CNN & AP$_{50}$ & 0.300 & 0.392 \\
    DAGr-S & COCO mAP & 0.304 & 0.301 \\
    \rowcolor{tabalt}DAGr-L & COCO mAP & 0.321 & 0.323 \\
    SSLA-S & COCO mAP & 0.334 & 0.339 \\
    \rowcolor{tabalt}SSLA-L & COCO mAP & 0.375 & 0.392 \\
    \midrule
    \rowcolor{tabgroup}\multicolumn{4}{l}{\emph{N-Caltech101}} \\
    AsyNet & AP$_{50}$ & 0.643 & 0.694 \\
    \rowcolor{tabalt}SlideGCN & AP$_{0.0:0.1:1.0}$ & 0.346 & 0.628 \\
    AEGNN & AP$_{0.0:0.1:1.0}$ & 0.595 & 0.595 \\
    \rowcolor{tabalt}DAGr-S & AP$_{50}$ & 0.702 & 0.693 \\
    DAGr-L & AP$_{50}$ & 0.732 & 0.722 \\
    \rowcolor{tabalt} SSLA-S & COCO mAP & 0.444 & 0.453 \\
    SSLA-L & COCO mAP & 0.515 & 0.502 \\
    \bottomrule
  \end{tabular}
\end{table}

\subsection{Discussion on the N-Caltech101 dataset}
\label{sec:supp-ncaltech}

We provide detailed discussion on the N-Caltech101 dataset, which is considered not suitable for benchmarking event-based object detection methods.
\cref{fig:ncaltech} demonstrates typical samples in the dataset.
Each sample has only one object, and most are large objects.
Under the COCO area thresholds $32^2$ and $96^2$ pixels, the small/medium/large box counts are 2/744/5810 for training, 0/98/679 for validation, and 0/105/801 for test.
Large objects account for 88.6\%, 87.4\%, and 88.4\% of the samples in these splits.
There are no small objects in the validation and test sets.

This imbalance of object size removes several demands that distinguish object detection from classification.
At a fixed IoU, large objects allow larger absolute localization errors than small objects.
The dataset therefore does not sufficiently test small-object localization or localization across different object sizes.
AEGNN and SlideGCN also achieve much higher mAP on N-Caltech101 than on the other datasets.
Their results show that performance on N-Caltech101 does not establish detection ability in natural scenes.
Therefore, N-Caltech101 is useful for classification evaluation, but is not an adequate benchmark for event-based object detection.
In our benchmark, we report results on it for comparison with previous EVANNs.
However, our controlled architecture study uses only Gen1, DSEC-Detection, and PKU-DAVIS-SOD, which are designed for object detection.

\subsection{Extended experimental results}

We provide full results for the experiments in the main paper, including the effect of detection heads (\cref{tab:head}), architecture (\cref{tab:arch-full}), input length (\cref{tab:length-full}), and the ablation of componenets of \textsc{Eva}-SSLA (\cref{tab:ablation}).
In addition to COCO mAP and latency, these results provide AP$_{50}$,  AP$_{75}$, AP$_s$, AP$_m$, AP$_l$, and per-event MACs, FLOPS.

\subsection{Quantitative analysis}
\label{sec:supp-quant}
\begin{table}[htb]
  \caption{\textbf{Decomposition of mAP variation.} Each dataset has two architecture settings and five operators. Sums of squares (SS) are shown in units of $10^{-3}$. $\eta^2$ is the share of the within-dataset total in percent. The pooled row sums SS across datasets before normalization.}
  \label{tab:quant}
  \centering
  \scriptsize
  \setlength{\tabcolsep}{2pt}
  \begin{tabular}{lrrrrrrr}
    \toprule
    \multirow{2}{*}{Dataset}& \multicolumn{2}{c}{Architecture} & \multicolumn{2}{c}{Operator} & \multicolumn{2}{c}{Remainder} & Total \\
    \cmidrule(lr){2-3}\cmidrule(lr){4-5}\cmidrule(lr){6-7}
    & SS & $\eta^2$ (\%) & SS & $\eta^2$ (\%) & SS & $\eta^2$ (\%) & SS \\
    \midrule
    Gen1 & 24.6016 & 90.18 & 1.6960 & 6.22 & 0.9844 & 3.61 & 27.2820 \\
    \rowcolor{tabalt}DSEC-Detection & 16.4025 & 49.63 & 15.9226 & 48.17 & 0.7270 & 2.20 & 33.0521 \\
    PKU-DAVIS-SOD & 5.0625 & 78.22 & 1.2676 & 19.59 & 0.1420 & 2.19 & 6.4721 \\
    \midrule
    \rowcolor{tabgroup}Pooled & 46.0666 & 68.96 & 18.8862 & 28.27 & 1.8534 & 2.77 & 66.8062 \\
    \bottomrule
  \end{tabular}
  \bigskip
\end{table}
\begin{table}[htb]
  \caption{\textbf{Sensitivity of the aggregate variance shares.}
  A refers to architecture, O refers to operator, and R refers to the remainder.
  Omitted means that the operator or dataset is removed for the corresponding analysis.}
  \label{tab:sensi}
  \centering
  \small
  \setlength{\tabcolsep}{11.6pt}
  \begin{tabular}{lrrr}
    \toprule
    Analysis & A (\%) & O (\%) & R (\%) \\
    \midrule
    Pooled & 68.96 & 28.27 & 2.77 \\
    \rowcolor{tabalt}Equal dataset weights & 72.67 & 24.66 & 2.67 \\
    \midrule
    \rowcolor{tabgroup}\multicolumn{4}{l}{\emph{Dataset omitted}} \\
    Gen1 & 54.31 & 43.49 & 2.20 \\
    \rowcolor{tabalt}DSEC-Detection & 87.88 & 8.78 & 3.34 \\
    PKU-DAVIS-SOD & 67.96 & 29.20 & 2.84 \\
    \midrule
    \rowcolor{tabgroup}\multicolumn{4}{l}{\emph{Operator omitted}} \\
    SSLA & 63.86 & 33.74 & 2.40 \\
    \rowcolor{tabalt}AsyNet & 71.88 & 25.36 & 2.76 \\
    DAGr & 65.72 & 31.46 & 2.82 \\
    \rowcolor{tabalt}Graph & 65.51 & 31.57 & 2.92 \\
    FARSE & 87.70 & 10.04 & 2.26 \\
    \bottomrule
  \end{tabular}
\end{table}

We do two-factor analysis of variance decomposition of accuracy for operator and architectural change.
Here we provide the details and sensitivity analysis.
For dataset $d$, let $y_{dao}$ be the mAP for architecture $a$ and operator $o$.
The means $\bar y_{da\cdot}$, $\bar y_{d\cdot o}$, and $\bar y_{d\cdot\cdot}$ average over operators, architectures, and all configurations, respectively.
We splits the total sum of squares (SS) into architecture ($A$), operator ($O$), and a remainder ($R$) as
\begin{align}
 SS_{A,d} &= 5\sum_{a=1}^{2}(\bar y_{da\cdot}-\bar y_{d\cdot\cdot})^2, \\
 SS_{O,d} &= 2\sum_{o=1}^{5}(\bar y_{d\cdot o}-\bar y_{d\cdot\cdot})^2, \\
 SS_{R,d} &= \sum_{a=1}^{2}\sum_{o=1}^{5}
 (y_{dao}-\bar y_{da\cdot}-\bar y_{d\cdot o}+\bar y_{d\cdot\cdot})^2.
\end{align}
Their shares $\eta^2_{k,d}$ are calculated as $SS_{k,d}/SS_{T,d}$ for $k\in\{A,O,R\}$ where
$SS_{T,d}=SS_{A,d}+SS_{O,d}+SS_{R,d}$ is the total variation  

For the sensitivity analysis, we pool datasets by summing their within-dataset sums of squares:
\begin{equation}
 \eta^2_{k,\mathrm{pooled}}=\frac{\sum_d SS_{k,d}}{\sum_d SS_{T,d}}.
\end{equation}
This excludes differences in average mAP between datasets and weights each dataset by its within-dataset variation.
Architecture accounts for 68.96\% of the pooled variation, compared with 28.27\% for the operator (\cref{tab:quant}).
The pooled architecture share remains larger with equal dataset weights and when removing any one dataset or operator (\cref{tab:sensi}).
We recompute the decomposition after each removal.

\subsection{FLOPS of dense methods}
\label{sec:supp-dense-flops}

Dense methods require to recompute all its activations for each new event.
Therefore, we count the FLOPS of dense methods with one forward pass with batch size 1, which is the common practice in the area of asynchronous event processing \cite{gehrig2024low, hao2026low}.
The count includes the backbone, neck, detection head and decoding.
Event representation construction and NMS are excluded.
We use the same standard to count FLOPS as the EVANNs, as explained in \cref{sec:supp-eval}.
A real multiply-accumulate counts as two FLOPS and a complex multiply-accumulate as eight.
Bias, activation and normalization operations are also counted.

\section{Qualitative Results}
\label{sec:supp-qualitative}
\begin{figure*}[htb]
  \centering
  \begin{tabular}{@{}*{2}{c@{\hspace{2pt}}}c@{}}
    \includegraphics[width=\dimexpr(\linewidth-4pt)/3\relax]{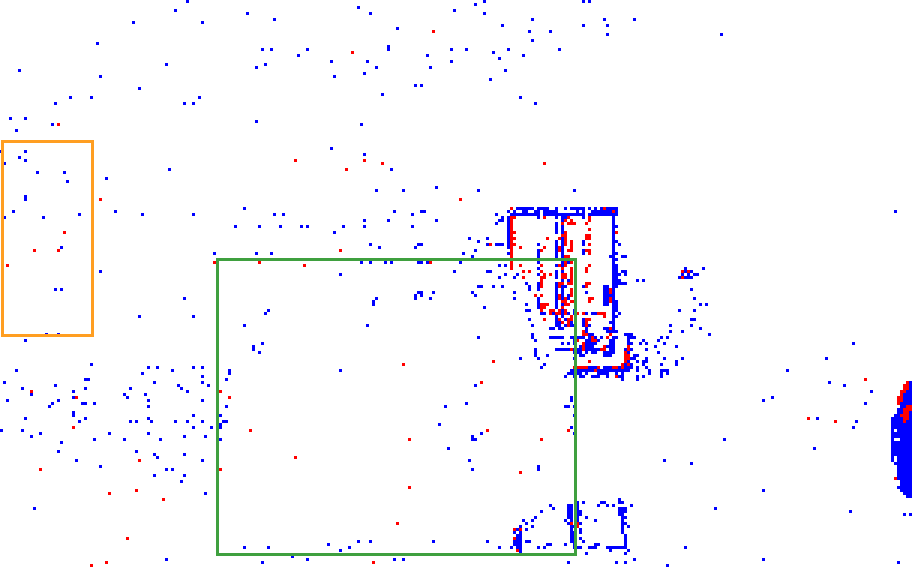}%
    \llap{\raisebox{4pt}[0pt][0pt]{\makebox[\dimexpr(\linewidth-4pt)/3\relax][l]{\hspace{2pt}\color{black}(a)}}} &
    \includegraphics[width=\dimexpr(\linewidth-4pt)/3\relax]{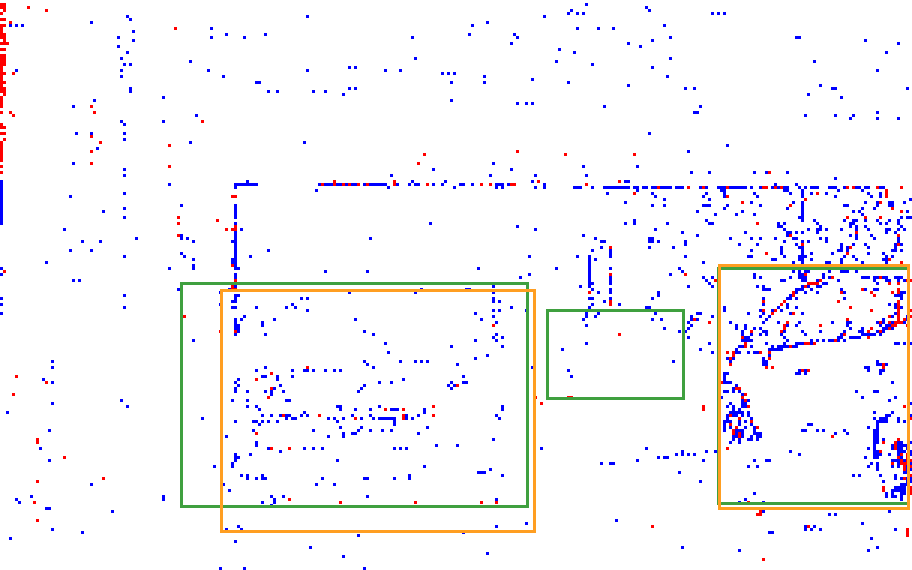}%
    \llap{\raisebox{4pt}[0pt][0pt]{\makebox[\dimexpr(\linewidth-4pt)/3\relax][l]{\hspace{2pt}\color{black}(b)}}} &
    \includegraphics[width=\dimexpr(\linewidth-4pt)/3\relax]{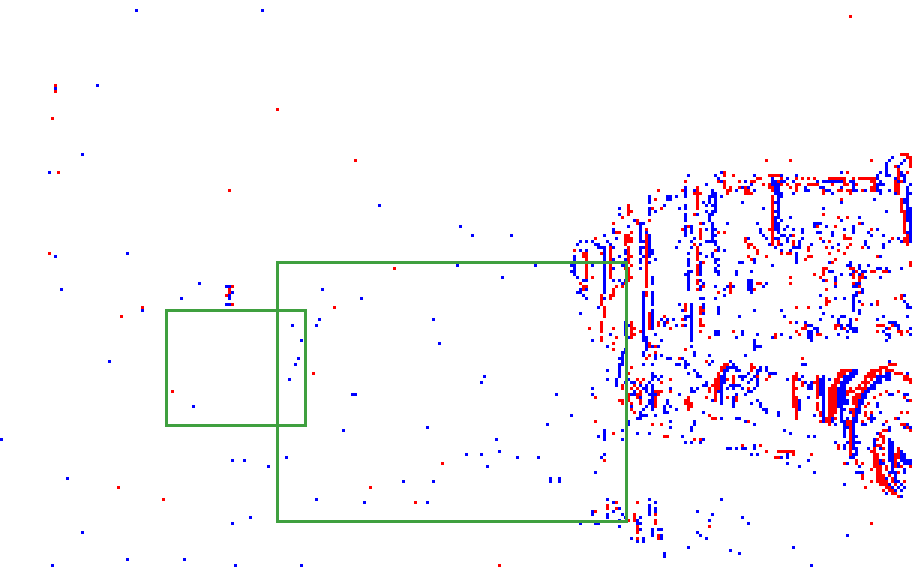}%
    \llap{\raisebox{4pt}[0pt][0pt]{\makebox[\dimexpr(\linewidth-4pt)/3\relax][l]{\hspace{2pt}\color{black}(c)}}} \\
    \includegraphics[width=\dimexpr(\linewidth-4pt)/3\relax]{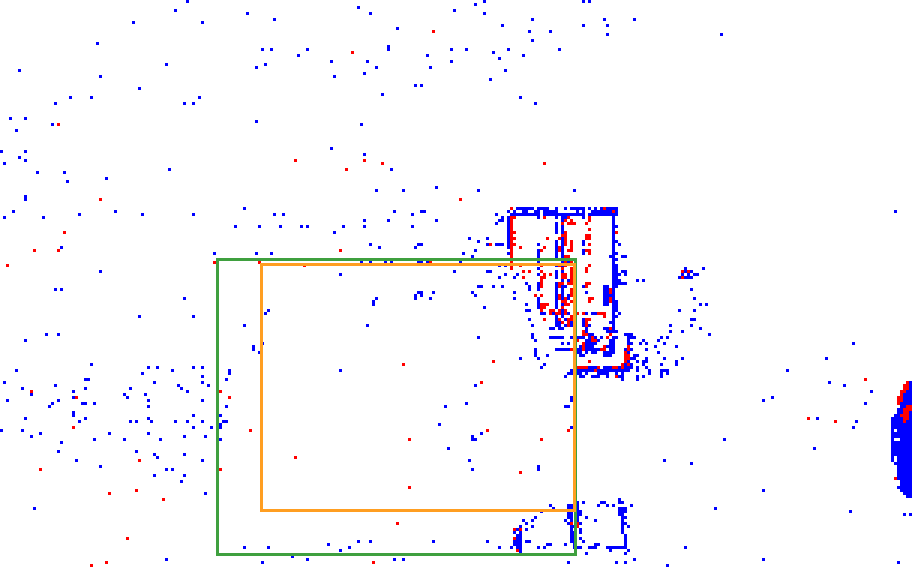} &
    \includegraphics[width=\dimexpr(\linewidth-4pt)/3\relax]{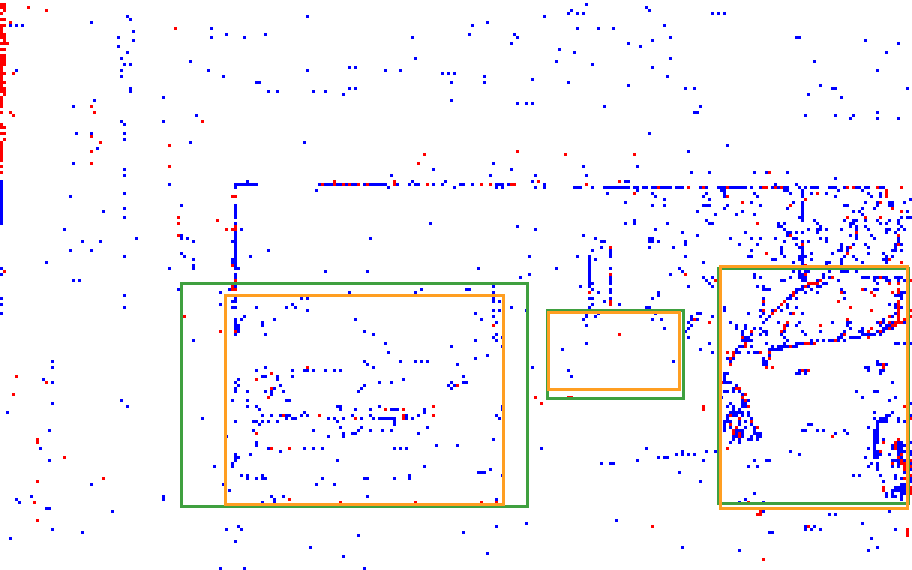} &
    \includegraphics[width=\dimexpr(\linewidth-4pt)/3\relax]{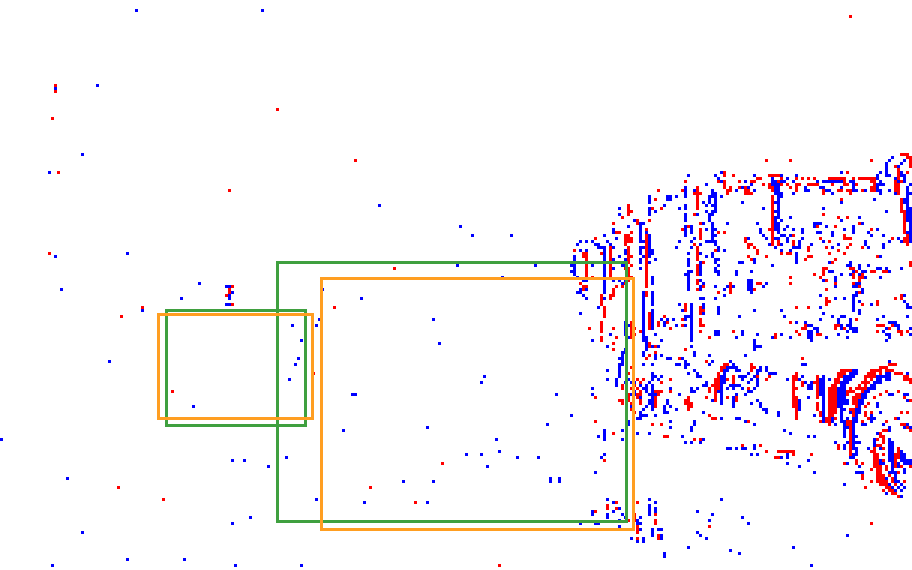}
  \end{tabular}
\caption{\textbf{Qualitative results on Gen1.} Each column is one sample. From top to bottom: SSLA-L predictions (baseline) and \textsc{Eva}-SSLA (ours). Green boxes denote ground truth and orange boxes denote predictions. (a)-(c) show improved recall of objects with sparse event inputs.}
\label{fig:gen1}
\end{figure*}

\begin{figure*}[htb]
  \centering
  \begin{tabular}{@{}*{2}{c@{\hspace{2pt}}}c@{}}
    \includegraphics[width=\dimexpr(\linewidth-4pt)/3\relax]{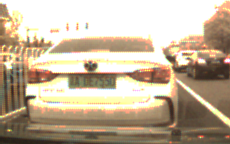}%
    \llap{\raisebox{3.7pt}[0pt][0pt]{\makebox[\dimexpr(\linewidth-4pt)/3\relax][l]{\hspace{2.3pt}\color{black}(a)}}}%
    \llap{\raisebox{4pt}[0pt][0pt]{\makebox[\dimexpr(\linewidth-4pt)/3\relax][l]{\hspace{2pt}\color{white}(a)}}} &
    \includegraphics[width=\dimexpr(\linewidth-4pt)/3\relax]{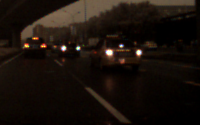}%
    \llap{\raisebox{3.7pt}[0pt][0pt]{\makebox[\dimexpr(\linewidth-4pt)/3\relax][l]{\hspace{2.3pt}\color{black}(b)}}}%
    \llap{\raisebox{4pt}[0pt][0pt]{\makebox[\dimexpr(\linewidth-4pt)/3\relax][l]{\hspace{2pt}\color{white}(b)}}} &
    \includegraphics[width=\dimexpr(\linewidth-4pt)/3\relax]{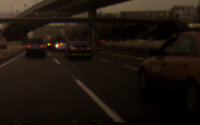}%
    \llap{\raisebox{3.7pt}[0pt][0pt]{\makebox[\dimexpr(\linewidth-4pt)/3\relax][l]{\hspace{2.3pt}\color{black}(c)}}}%
    \llap{\raisebox{4pt}[0pt][0pt]{\makebox[\dimexpr(\linewidth-4pt)/3\relax][l]{\hspace{2pt}\color{white}(c)}}} \\
    \includegraphics[width=\dimexpr(\linewidth-4pt)/3\relax]{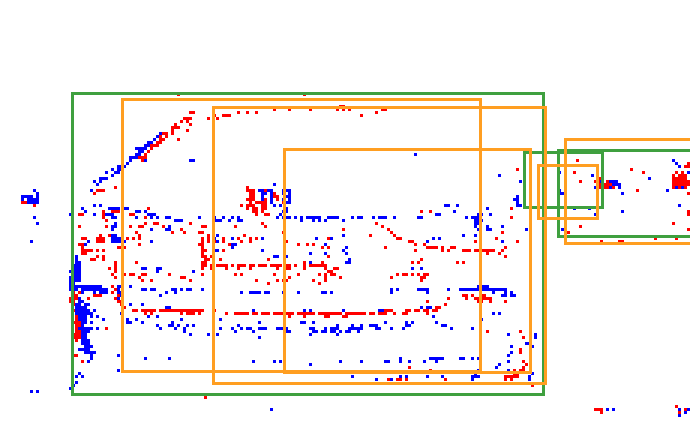} &
    \includegraphics[width=\dimexpr(\linewidth-4pt)/3\relax]{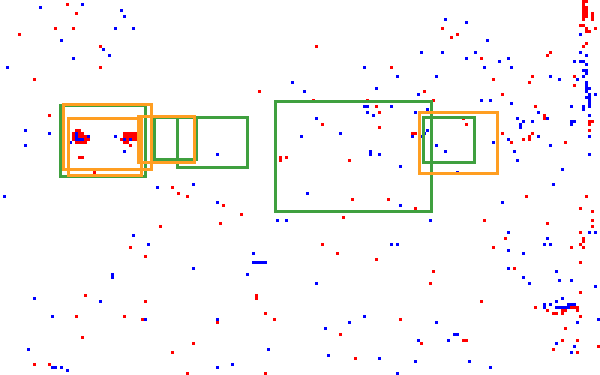} &
    \includegraphics[width=\dimexpr(\linewidth-4pt)/3\relax]{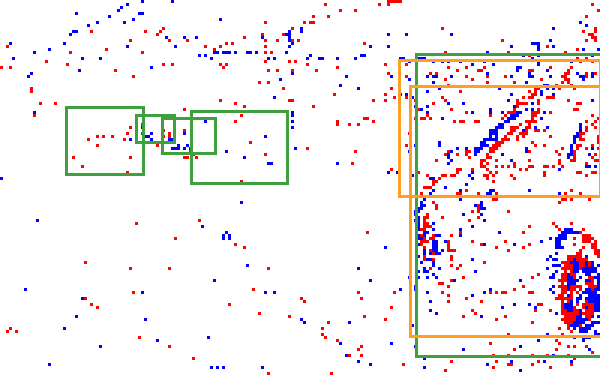} \\
    \includegraphics[width=\dimexpr(\linewidth-4pt)/3\relax]{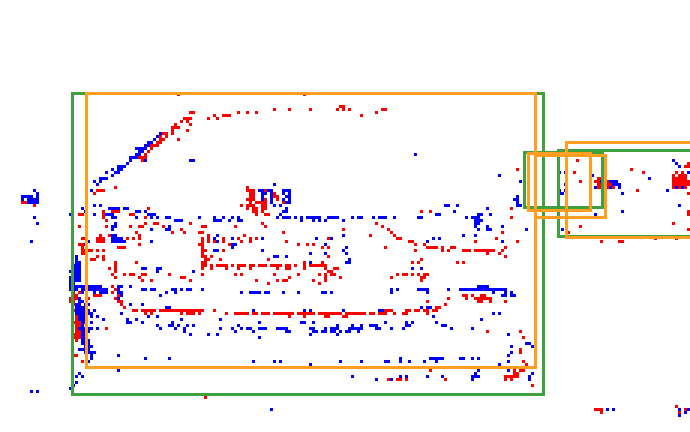} &
    \includegraphics[width=\dimexpr(\linewidth-4pt)/3\relax]{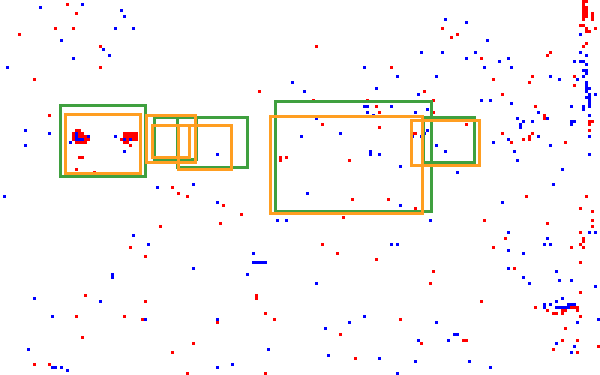} &
    \includegraphics[width=\dimexpr(\linewidth-4pt)/3\relax]{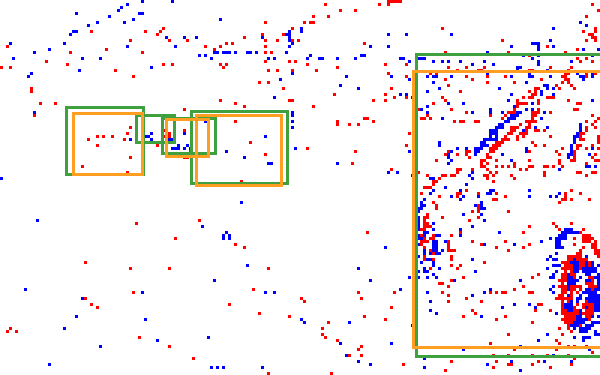}
  \end{tabular}
\caption{\textbf{Qualitative results on PKU-DAVIS-SOD.} Each column is one sample. From top to bottom: RGB images, SSLA-L predictions (baseline), and \textsc{Eva}-SSLA predictions (ours). Green boxes denote ground truth and orange boxes denote predictions. (a) shows improved localization of large objects and (b)-(c) shows improved recall of objects with sparse inputs.}
\label{fig:pku}
\end{figure*}

We provide more visualizations of the detection results on Gen1 and PKU-DAVIS-SOD datasets.
On Gen1, as illustrated in \cref{fig:gen1} (a)-(c), longer temporal context from input improves the recall of objects with sparse events, caused by small relative motion between the object with the event camera.
On PKU-DAVIS-SOD, as shown in \cref{fig:pku} (a), \textsc{Eva}-SSLA shows improved localization of large objects because of larger head strides. 
In \cref{fig:pku} (b)-(c), it is also shown that our method improves recall of objects with sparse event input thanks to longer temporal context.

\begin{table*}[htbp]
  \caption{\textbf{Benchmark of existing EVANNs with \openeva.} All methods are implemented and retrained with their original model architecture, and then evaluated under our unified protocol. We report accuracy metrics under the COCO protocol, and MMACs and MFLOPS per new event for computational cost, and per-event latency measured with the C++ recurrent implementation on a single core of an AMD EPYC 9654 CPU. For MACs, FLOPS and latency, we report the average $\pm$ standard deviation. The best results are marked in \best{green} for each dataset.
  }
  \centering
  \scriptsize
  \setlength{\tabcolsep}{8.8pt}
  \begin{tabular}{lccccccccc}
    \toprule
    Method & mAP$\uparrow$ & AP$_{50}\uparrow$ & AP$_{75}\uparrow$ & AP$_s\uparrow$ & AP$_m\uparrow$ & AP$_l\uparrow$ & MMACs$\downarrow$ & MFLOPS$\downarrow$ & Latency ($\mu$s)$\downarrow$ \\
    \midrule
    \rowcolor{tabgroup}\multicolumn{10}{l}{\emph{Gen1}} \\
    AsyNet & 0.145 & 0.344 & 0.103 & 0.082 & 0.188 & 0.179 & 72.430\,\std{10.478} & 144.909\,\std{20.962} & 5254.01\,\std{599.44} \\
    \rowcolor{tabalt}SlideGCN & 0.018 & 0.065 & 0.003 & 0.003 & 0.026 & 0.013 & 37.823\,\std{8.097} & 75.814\,\std{16.227} & 2426.42\,\std{485.30} \\
    AEGNN & 0.022 & 0.077 & 0.008 & 0.004 & 0.032 & 0.031 & 177.613\,\std{126.396} & 358.735\,\std{255.259} & 13840.30\,\std{9681.24} \\
    \rowcolor{tabalt}FARSE-CNN & 0.055 & 0.168 & 0.025 & 0.014 & 0.079 & 0.115 & 0.088\,\std{0.003} & 0.180\,\std{0.006} & 9.01\,\std{0.28} \\
    DAGr-S & 0.236 & 0.479 & 0.204 & 0.139 & 0.319 & 0.218 & 1.816\,\std{1.142} & 3.666\,\std{2.302} & 180.31\,\std{108.54} \\
    \rowcolor{tabalt}DAGr-L & 0.266 & 0.520 & 0.240 & 0.163 & 0.355 & \best{0.279} & 6.719\,\std{4.244} & 13.504\,\std{8.521} & 643.36\,\std{397.20} \\
    SSLA-S & 0.339 & 0.634 & 0.312 & 0.262 & 0.416 & 0.169 & 0.047\,\std{0.004} & 0.096\,\std{0.007} & 6.84\,\std{0.35} \\
    \rowcolor{tabalt}SSLA-L & \best{0.392} & \best{0.698} & \best{0.382} & \best{0.316} & \best{0.469} & 0.203 & 0.330\,\std{0.025} & 0.667\,\std{0.050} & 24.70\,\std{1.67} \\
    \midrule
    \rowcolor{tabgroup}\multicolumn{10}{l}{\emph{N-Caltech101}} \\
    AsyNet & 0.438 & 0.694 & 0.467 & -- & 0.203 & 0.460 & 85.006\,\std{8.297} & 170.070\,\std{16.599} & 5799.06\,\std{461.77} \\
    \rowcolor{tabalt}SlideGCN & 0.334 & 0.650 & 0.283 & -- & 0.135 & 0.352 & 58.452\,\std{4.434} & 117.133\,\std{8.884} & 4017.73\,\std{272.92} \\
    AEGNN & 0.284 & 0.545 & 0.250 & -- & 0.098 & 0.299 & 82.454\,\std{32.834} & 166.383\,\std{66.330} & 6486.57\,\std{2509.60} \\
    \rowcolor{tabalt}FARSE-CNN & 0.341 & 0.539 & 0.365 & -- & 0.175 & 0.358 & 0.085\,\std{0.003} & 0.173\,\std{0.006} & 8.78\,\std{0.32} \\
    DAGr-S & 0.476 & 0.693 & 0.540 & -- & 0.224 & 0.497 & 3.172\,\std{0.776} & 6.391\,\std{1.562} & 271.81\,\std{63.57} \\
    \rowcolor{tabalt}DAGr-L & \best{0.506} & \best{0.722} & 0.562 & -- & \best{0.285} & 0.524 & 10.875\,\std{2.615} & 21.840\,\std{5.249} & 893.74\,\std{215.51} \\
    SSLA-S & 0.453 & 0.682 & 0.507 & -- & 0.239 & 0.472 & 0.038\,\std{0.002} & 0.079\,\std{0.004} & 6.24\,\std{0.24} \\
    \rowcolor{tabalt}SSLA-L & 0.502 & 0.712 & \best{0.572} & -- & 0.232 & \best{0.526} & 0.269\,\std{0.013} & 0.544\,\std{0.026} & 22.53\,\std{1.18} \\
    \midrule
    \rowcolor{tabgroup}\multicolumn{10}{l}{\emph{DSEC-Detection}} \\
    AsyNet & 0.119 & 0.298 & 0.073 & 0.042 & 0.123 & 0.217 & 139.819\,\std{8.733} & 279.702\,\std{17.471} & 13615.19\,\std{502.23} \\
    \rowcolor{tabalt}SlideGCN & 0.008 & 0.031 & 0.002 & 0.003 & 0.020 & 0.067 & 43.753\,\std{8.536} & 87.698\,\std{17.102} & 2766.77\,\std{510.11} \\
    AEGNN & 0.018 & 0.056 & 0.008 & 0.002 & 0.042 & 0.174 & 232.008\,\std{192.074} & 468.592\,\std{387.825} & 19193.42\,\std{15889.12} \\
    \rowcolor{tabalt}FARSE-CNN & 0.021 & 0.071 & 0.008 & 0.005 & 0.011 & 0.091 & 0.089\,\std{0.004} & 0.182\,\std{0.007} & 9.60\,\std{0.53} \\
    DAGr-S & 0.165 & 0.342 & 0.140 & 0.095 & 0.335 & 0.649 & 2.970\,\std{1.572} & 5.993\,\std{3.167} & 290.99\,\std{127.01} \\
    \rowcolor{tabalt}DAGr-L & 0.180 & 0.365 & 0.156 & 0.106 & 0.365 & \best{0.671} & 11.087\,\std{5.925} & 22.275\,\std{11.896} & 1017.05\,\std{474.34} \\
    SSLA-S & 0.272 & 0.557 & 0.227 & 0.160 & 0.319 & 0.254 & 0.065\,\std{0.014} & 0.133\,\std{0.029} & 8.31\,\std{1.52} \\
    \rowcolor{tabalt}SSLA-L & \best{0.323} & \best{0.616} & \best{0.293} & \best{0.190} & \best{0.373} & 0.298 & 0.460\,\std{0.102} & 0.926\,\std{0.205} & 31.45\,\std{6.40} \\
    \midrule
    \rowcolor{tabgroup}\multicolumn{10}{l}{\emph{PKU-DAVIS-SOD}} \\
    AsyNet & 0.064 & 0.192 & 0.026 & 0.026 & 0.102 & 0.214 & 86.879\,\std{11.491} & 173.813\,\std{22.989} & 6360.39\,\std{641.10} \\
    \rowcolor{tabalt}SlideGCN & 0.008 & 0.027 & 0.001 & 0.001 & 0.008 & 0.048 & 48.830\,\std{6.620} & 97.866\,\std{13.265} & 3042.14\,\std{360.54} \\
    AEGNN & 0.006 & 0.025 & 0.002 & 0.001 & 0.009 & 0.046 & 122.960\,\std{80.593} & 248.362\,\std{162.801} & 9538.67\,\std{6211.93} \\
    \rowcolor{tabalt}FARSE-CNN & 0.019 & 0.063 & 0.009 & 0.003 & 0.025 & 0.174 & 0.096\,\std{0.003} & 0.197\,\std{0.006} & 10.09\,\std{0.32} \\
    DAGr-S & 0.138 & 0.312 & 0.103 & 0.060 & 0.235 & 0.404 & 3.453\,\std{1.182} & 6.968\,\std{2.382} & 320.35\,\std{94.59} \\
    \rowcolor{tabalt}DAGr-L & 0.156 & 0.340 & 0.122 & 0.075 & 0.257 & \best{0.438} & 12.834\,\std{4.483} & 25.785\,\std{8.999} & 1127.89\,\std{348.95} \\
    SSLA-S & 0.162 & 0.375 & 0.115 & 0.109 & 0.257 & 0.197 & 0.058\,\std{0.004} & 0.118\,\std{0.008} & 7.96\,\std{0.46} \\
    \rowcolor{tabalt}SSLA-L & \best{0.196} & \best{0.426} & \best{0.153} & \best{0.138} & \best{0.311} & 0.248 & 0.406\,\std{0.028} & 0.819\,\std{0.056} & 30.50\,\std{1.98} \\
    \bottomrule
  \end{tabular}
  \label{tab:openeva-full}
\end{table*}
\begin{table*}[htb]
  \caption{\textbf{Detailed results on unifying detection heads.} The YOLOv1 head of each method is replaced by a YOLOX head, with the rest of the method unchanged. The best results are marked as \best{green} for each setting.}
  \centering
  \scriptsize
  \setlength{\tabcolsep}{6.8pt}
  \begin{tabular}{llccccccccc}
    \toprule
    Method & Head & mAP$\uparrow$ & AP$_{50}\uparrow$ & AP$_{75}\uparrow$ & AP$_s\uparrow$ & AP$_m\uparrow$ & AP$_l\uparrow$ & MMACs$\downarrow$ & MFLOPS$\downarrow$ & Latency ($\mu$s)$\downarrow$ \\
    \midrule
    \rowcolor{tabgroup}\multicolumn{11}{l}{\emph{Gen1}} \\
    AsyNet & YOLOv1 & 0.145 & 0.344 & 0.103 & 0.082 & 0.188 & 0.179 & 72.430\,\std{10.478} & 144.909\,\std{20.962} & 5254.01\,\std{599.44} \\
    AsyNet & YOLOX & \best{0.258} & \best{0.483} & \best{0.244} & \best{0.166} & \best{0.331} & \best{0.285} & 63.039\,\std{10.719} & 126.141\,\std{21.447} & 3718.74\,\std{619.23} \\
    \rowcolor{tabalt}SlideGCN & YOLOv1 & 0.018 & 0.065 & 0.003 & 0.003 & 0.026 & 0.013 & 37.823\,\std{8.097} & 75.814\,\std{16.227} & 2426.42\,\std{485.30} \\
    \rowcolor{tabalt}SlideGCN & YOLOX & \best{0.156} & \best{0.361} & \best{0.116} & \best{0.095} & \best{0.214} & \best{0.120} & 37.729\,\std{8.437} & 75.635\,\std{16.908} & 2270.68\,\std{492.57} \\
    AEGNN & YOLOv1 & 0.022 & 0.077 & 0.008 & 0.004 & 0.032 & 0.031 & 177.613\,\std{126.396} & 358.735\,\std{255.259} & 13840.30\,\std{9681.24} \\
    AEGNN & YOLOX & \best{0.134} & \best{0.327} & \best{0.090} & \best{0.074} & \best{0.184} & \best{0.076} & 177.329\,\std{126.353} & 358.174\,\std{255.174} & 14855.88\,\std{10548.65} \\
    \rowcolor{tabalt}FARSE-CNN & YOLOv1 & 0.055 & 0.168 & 0.025 & 0.014 & 0.079 & 0.115 & 0.088\,\std{0.003} & 0.180\,\std{0.006} & 9.01\,\std{0.28} \\
    \rowcolor{tabalt}FARSE-CNN & YOLOX & \best{0.198} & \best{0.434} & \best{0.154} & \best{0.105} & \best{0.276} & \best{0.220} & 0.085\,\std{0.003} & 0.175\,\std{0.006} & 8.83\,\std{0.26} \\
    \midrule
    \rowcolor{tabgroup}\multicolumn{11}{l}{\emph{N-Caltech101}} \\
    AsyNet & YOLOv1 & \best{0.438} & \best{0.694} & \best{0.467} & -- & 0.203 & \best{0.460} & 85.006\,\std{8.297} & 170.070\,\std{16.599} & 5799.06\,\std{461.77} \\
    AsyNet & YOLOX & 0.393 & 0.629 & 0.425 & -- & \best{0.231} & 0.406 & 74.850\,\std{8.461} & 149.776\,\std{16.928} & 3980.36\,\std{432.52} \\
    \rowcolor{tabalt}SlideGCN & YOLOv1 & \best{0.334} & \best{0.650} & \best{0.283} & -- & \best{0.135} & \best{0.352} & 58.452\,\std{4.434} & 117.133\,\std{8.884} & 4017.73\,\std{272.92} \\
    \rowcolor{tabalt}SlideGCN & YOLOX & 0.287 & 0.561 & 0.235 & -- & 0.132 & 0.298 & 54.423\,\std{4.596} & 109.086\,\std{9.208} & 3288.68\,\std{271.21} \\
    AEGNN & YOLOv1 & \best{0.284} & \best{0.545} & \best{0.250} & -- & \best{0.098} & \best{0.299} & 82.454\,\std{32.834} & 166.383\,\std{66.330} & 6486.57\,\std{2509.60} \\
    AEGNN & YOLOX & 0.103 & 0.210 & 0.089 & -- & 0.046 & 0.107 & 72.758\,\std{32.907} & 146.999\,\std{66.476} & 5937.11\,\std{2734.23} \\
    \rowcolor{tabalt}FARSE-CNN & YOLOv1 & 0.341 & 0.539 & 0.365 & -- & 0.175 & 0.358 & 0.085\,\std{0.003} & 0.173\,\std{0.006} & 8.78\,\std{0.32} \\
    \rowcolor{tabalt}FARSE-CNN & YOLOX & \best{0.364} & \best{0.592} & \best{0.399} & -- & \best{0.214} & \best{0.376} & 0.081\,\std{0.003} & 0.166\,\std{0.006} & 8.68\,\std{0.27} \\
    \midrule
    \rowcolor{tabgroup}\multicolumn{11}{l}{\emph{DSEC-Detection}} \\
    AsyNet & YOLOv1 & 0.119 & 0.298 & 0.073 & 0.042 & 0.123 & 0.217 & 139.819\,\std{8.733} & 279.702\,\std{17.471} & 13615.19\,\std{502.23} \\
    AsyNet & YOLOX & \best{0.290} & \best{0.542} & \best{0.273} & \best{0.121} & \best{0.322} & \best{0.436} & 82.713\,\std{8.586} & 165.510\,\std{17.176} & 4500.59\,\std{439.92} \\
    \rowcolor{tabalt}SlideGCN & YOLOv1 & 0.008 & 0.031 & 0.002 & 0.003 & 0.020 & 0.067 & 43.753\,\std{8.536} & 87.698\,\std{17.102} & 2766.77\,\std{510.11} \\
    \rowcolor{tabalt}SlideGCN & YOLOX & \best{0.118} & \best{0.269} & \best{0.091} & \best{0.070} & \best{0.243} & \best{0.318} & 43.683\,\std{8.929} & 87.568\,\std{17.889} & 2647.89\,\std{540.44} \\
    AEGNN & YOLOv1 & 0.018 & 0.056 & 0.008 & 0.002 & 0.042 & 0.174 & 232.008\,\std{192.074} & 468.592\,\std{387.825} & 19193.42\,\std{15889.12} \\
    AEGNN & YOLOX & \best{0.087} & \best{0.220} & \best{0.054} & \best{0.045} & \best{0.202} & \best{0.233} & 231.741\,\std{192.034} & 468.063\,\std{387.744} & 19145.65\,\std{15890.11} \\
    \rowcolor{tabalt}FARSE-CNN & YOLOv1 & 0.021 & 0.071 & 0.008 & 0.005 & 0.011 & 0.091 & 0.089\,\std{0.004} & 0.182\,\std{0.007} & 9.60\,\std{0.53} \\
    \rowcolor{tabalt}FARSE-CNN & YOLOX & \best{0.166} & \best{0.371} & \best{0.124} & \best{0.043} & \best{0.178} & \best{0.333} & 0.086\,\std{0.003} & 0.177\,\std{0.007} & 9.55\,\std{0.49} \\
    \midrule
    \rowcolor{tabgroup}\multicolumn{11}{l}{\emph{PKU-DAVIS-SOD}} \\
    AsyNet & YOLOv1 & 0.064 & 0.192 & 0.026 & 0.026 & 0.102 & 0.214 & 86.879\,\std{11.491} & 173.813\,\std{22.989} & 6360.39\,\std{641.10} \\
    AsyNet & YOLOX & \best{0.155} & \best{0.342} & \best{0.119} & \best{0.086} & \best{0.237} & \best{0.350} & 73.727\,\std{11.946} & 147.527\,\std{23.903} & 4140.33\,\std{663.44} \\
    \rowcolor{tabalt}SlideGCN & YOLOv1 & 0.008 & 0.027 & 0.001 & 0.001 & 0.008 & 0.048 & 48.830\,\std{6.620} & 97.866\,\std{13.265} & 3042.14\,\std{360.54} \\
    \rowcolor{tabalt}SlideGCN & YOLOX & \best{0.060} & \best{0.171} & \best{0.027} & \best{0.022} & \best{0.115} & \best{0.159} & 49.020\,\std{6.794} & 98.257\,\std{13.614} & 2953.63\,\std{380.00} \\
    AEGNN & YOLOv1 & 0.006 & 0.025 & 0.002 & 0.001 & 0.009 & 0.046 & 122.960\,\std{80.593} & 248.362\,\std{162.801} & 9538.67\,\std{6211.93} \\
    AEGNN & YOLOX & \best{0.064} & \best{0.181} & \best{0.027} & \best{0.027} & \best{0.121} & \best{0.131} & 122.625\,\std{80.568} & 247.698\,\std{162.752} & 9381.47\,\std{6201.47} \\
    \rowcolor{tabalt}FARSE-CNN & YOLOv1 & 0.019 & 0.063 & 0.009 & 0.003 & 0.025 & 0.174 & 0.096\,\std{0.003} & 0.197\,\std{0.006} & 10.09\,\std{0.32} \\
    \rowcolor{tabalt}FARSE-CNN & YOLOX & \best{0.100} & \best{0.241} & \best{0.067} & \best{0.036} & \best{0.186} & \best{0.293} & 0.093\,\std{0.003} & 0.191\,\std{0.006} & 9.57\,\std{0.29} \\
    \bottomrule
  \end{tabular}
  \label{tab:head}
\end{table*}
\begin{table*}[htb]
  \caption{\textbf{Detailed results on unifying architecture.} We unify the neural network architecture for different methods. The best results are marked in \best{green} for each setting.}
  \centering
  \scriptsize
  \setlength{\tabcolsep}{8.7pt}
  \begin{tabular}{lccccccccc}
    \toprule
    Model & mAP$\uparrow$ & AP$_{50}\uparrow$ & AP$_{75}\uparrow$ & AP$_s\uparrow$ & AP$_m\uparrow$ & AP$_l\uparrow$ & MMACs$\downarrow$ & MFLOPS$\downarrow$ & Latency ($\mu$s)$\downarrow$ \\
    \midrule
    \rowcolor{tabgroup}\multicolumn{10}{l}{\emph{Gen1, two spatial aggregations per stage}} \\
    \eva{SSLA} & 0.215 & 0.465 & 0.169 & 0.179 & \best{0.260} & 0.053 & 0.018\,\std{0.001} & 0.037\,\std{0.003} & 3.14\,\std{0.14} \\
    \rowcolor{tabalt}\eva{AsyNet} & 0.195 & 0.391 & 0.170 & 0.158 & 0.236 & 0.037 & 7.686\,\std{0.749} & 15.409\,\std{1.501} & 494.40\,\std{41.31} \\
    \eva{DAGr} & 0.208 & 0.446 & 0.169 & 0.178 & 0.246 & 0.045 & 2.126\,\std{0.816} & 4.291\,\std{1.645} & 187.56\,\std{68.57} \\
    \rowcolor{tabalt}\eva{Graph} & \best{0.220} & \best{0.466} & \best{0.178} & \best{0.199} & 0.253 & 0.046 & 15.119\,\std{4.300} & 30.765\,\std{8.705} & 1363.65\,\std{324.88} \\
    \eva{FARSE} & 0.204 & 0.444 & 0.157 & 0.173 & 0.245 & \best{0.065} & 0.096\,\std{0.008} & 0.196\,\std{0.015} & 13.98\,\std{0.69} \\
    \midrule
    \rowcolor{tabgroup}\multicolumn{10}{l}{\emph{Gen1, four spatial aggregations per stage}} \\
    \eva{SSLA} & \best{0.339} & \best{0.634} & \best{0.312} & 0.262 & \best{0.416} & \best{0.169} & 0.047\,\std{0.004} & 0.096\,\std{0.007} & 6.84\,\std{0.35} \\
    \rowcolor{tabalt}\eva{AsyNet} & 0.314 & 0.567 & 0.303 & 0.239 & 0.388 & 0.164 & 40.757\,\std{5.901} & 81.656\,\std{11.814} & 2590.32\,\std{342.35} \\
    \eva{DAGr} & 0.295 & 0.569 & 0.266 & 0.235 & 0.360 & 0.097 & 12.773\,\std{6.374} & 25.721\,\std{12.829} & 1120.15\,\std{541.11} \\
    \rowcolor{tabalt}\eva{Graph} & 0.315 & 0.597 & 0.286 & \best{0.265} & 0.377 & 0.113 & 90.710\,\std{32.329} & 186.041\,\std{65.411} & 9927.57\,\std{2562.73} \\
    \eva{FARSE} & 0.275 & 0.547 & 0.238 & 0.218 & 0.337 & 0.122 & 0.222\,\std{0.016} & 0.458\,\std{0.032} & 39.43\,\std{1.53} \\
    \midrule
    \rowcolor{tabgroup}\multicolumn{10}{l}{\emph{DSEC-Detection, two spatial aggregations per stage}} \\
    \eva{SSLA} & 0.173 & 0.412 & 0.114 & 0.121 & 0.208 & 0.108 & 0.030\,\std{0.006} & 0.061\,\std{0.013} & 4.55\,\std{0.73} \\
    \rowcolor{tabalt}\eva{AsyNet} & \best{0.206} & \best{0.450} & \best{0.162} & \best{0.146} & \best{0.243} & 0.139 & 8.235\,\std{1.034} & 16.511\,\std{2.068} & 532.84\,\std{56.49} \\
    \eva{DAGr} & 0.173 & 0.405 & 0.118 & 0.124 & 0.202 & \best{0.141} & 6.396\,\std{1.922} & 12.889\,\std{3.872} & 572.59\,\std{136.06} \\
    \rowcolor{tabalt}\eva{Graph} & 0.170 & 0.379 & 0.126 & 0.117 & 0.202 & 0.123 & 78.660\,\std{25.541} & 159.826\,\std{51.781} & 6940.17\,\std{1947.23} \\
    \eva{FARSE} & 0.104 & 0.280 & 0.052 & 0.073 & 0.122 & 0.085 & 0.097\,\std{0.011} & 0.199\,\std{0.022} & 14.62\,\std{1.20} \\
    \midrule
    \rowcolor{tabgroup}\multicolumn{10}{l}{\emph{DSEC-Detection, four spatial aggregations per stage}} \\
    \eva{SSLA} & 0.272 & 0.557 & 0.227 & 0.160 & 0.319 & 0.254 & 0.065\,\std{0.014} & 0.133\,\std{0.029} & 8.31\,\std{1.52} \\
    \rowcolor{tabalt}\eva{AsyNet} & \best{0.310} & \best{0.603} & \best{0.276} & \best{0.175} & \best{0.359} & \best{0.286} & 46.084\,\std{8.910} & 92.327\,\std{17.829} & 2927.47\,\std{529.09} \\
    \eva{DAGr} & 0.245 & 0.497 & 0.210 & 0.138 & 0.285 & 0.241 & 47.493\,\std{18.611} & 95.509\,\std{37.412} & 4521.33\,\std{1436.29} \\
    \rowcolor{tabalt}\eva{Graph} & 0.237 & 0.471 & 0.209 & 0.138 & 0.276 & 0.253 & 635.412\,\std{271.976} & 1295.289\,\std{551.642} & 58365.62\,\std{21167.76} \\
    \eva{FARSE} & 0.167 & 0.394 & 0.111 & 0.094 & 0.196 & 0.151 & 0.225\,\std{0.023} & 0.463\,\std{0.047} & 40.20\,\std{2.43} \\
    \midrule
    \rowcolor{tabgroup}\multicolumn{10}{l}{\emph{PKU-DAVIS-SOD, two spatial aggregations per stage}} \\
    \eva{SSLA} & 0.109 & 0.278 & 0.064 & 0.077 & 0.166 & 0.085 & 0.022\,\std{0.002} & 0.046\,\std{0.003} & 3.75\,\std{0.21} \\
    \rowcolor{tabalt}\eva{AsyNet} & \best{0.124} & 0.300 & \best{0.081} & 0.089 & \best{0.179} & \best{0.115} & 8.558\,\std{0.550} & 17.155\,\std{1.102} & 546.51\,\std{31.70} \\
    \eva{DAGr} & 0.115 & 0.288 & 0.069 & 0.080 & 0.177 & 0.094 & 3.681\,\std{0.644} & 7.423\,\std{1.296} & 325.00\,\std{51.82} \\
    \rowcolor{tabalt}\eva{Graph} & 0.121 & \best{0.301} & 0.072 & \best{0.090} & 0.169 & 0.094 & 20.119\,\std{4.250} & 40.808\,\std{8.618} & 1769.96\,\std{369.93} \\
    \eva{FARSE} & 0.100 & 0.255 & 0.058 & 0.072 & 0.150 & 0.087 & 0.118\,\std{0.008} & 0.243\,\std{0.017} & 16.35\,\std{0.89} \\
    \midrule
    \rowcolor{tabgroup}\multicolumn{10}{l}{\emph{PKU-DAVIS-SOD, four spatial aggregations per stage}} \\
    \eva{SSLA} & 0.162 & 0.375 & 0.115 & 0.109 & 0.257 & 0.197 & 0.058\,\std{0.004} & 0.118\,\std{0.008} & 7.96\,\std{0.46} \\
    \rowcolor{tabalt}\eva{AsyNet} & \best{0.174} & \best{0.386} & \best{0.133} & \best{0.120} & 0.261 & \best{0.199} & 48.240\,\std{5.763} & 96.638\,\std{11.538} & 3049.22\,\std{333.05} \\
    \eva{DAGr} & 0.153 & 0.351 & 0.111 & 0.100 & 0.253 & 0.175 & 23.478\,\std{4.871} & 47.258\,\std{9.794} & 2140.99\,\std{433.68} \\
    \rowcolor{tabalt}\eva{Graph} & 0.171 & \best{0.386} & 0.125 & \best{0.120} & \best{0.274} & 0.168 & 129.633\,\std{28.953} & 263.721\,\std{58.963} & 11755.17\,\std{2863.70} \\
    \eva{FARSE} & 0.134 & 0.322 & 0.088 & 0.092 & 0.209 & 0.140 & 0.270\,\std{0.018} & 0.556\,\std{0.036} & 44.53\,\std{2.10} \\
    \bottomrule
  \end{tabular}
  \label{tab:arch-full}
\end{table*}
\begin{table*}[htb]
  \caption{\textbf{Detailed results on changing input sequence length.} We train each model on Gen1, with input sequences 50K and 100K. The models are evaluated on the test set of Gen1.}
  \centering
  \scriptsize
  \setlength{\tabcolsep}{7.5pt}
  \begin{tabular}{lcccccccccc}
    \toprule
    Model & Events & mAP$\uparrow$ & AP$_{50}\uparrow$ & AP$_{75}\uparrow$ & AP$_s\uparrow$ & AP$_m\uparrow$ & AP$_l\uparrow$ & MMACs$\downarrow$ & MFLOPS$\downarrow$ & Latency ($\mu$s)$\downarrow$ \\
    \midrule
    \eva{SSLA} & 50K & 0.339 & 0.634 & 0.312 & 0.262 & 0.416 & {0.169} & 0.047\,\std{0.004} & 0.096\,\std{0.007} & 6.84\,\std{0.35} \\
    \eva{SSLA} & 100K & {0.371} & {0.680} & {0.354} & 0.298 & {0.444} & 0.167 & 0.041\,\std{0.002} & 0.085\,\std{0.003} & 6.46\,\std{0.19} \\
    \rowcolor{tabalt}\eva{AsyNet} & 50K & 0.314 & 0.567 & 0.303 & 0.239 & 0.388 & 0.164 & 40.757\,\std{5.901} & 81.656\,\std{11.814} & 2590.32\,\std{342.35} \\
    \rowcolor{tabalt}\eva{AsyNet} & 100K & 0.296 & 0.532 & 0.290 & 0.227 & 0.364 & 0.149 & 44.822\,\std{5.333} & 89.791\,\std{10.674} & 2854.94\,\std{298.38} \\
    \eva{DAGr} & 50K & 0.295 & 0.569 & 0.266 & 0.235 & 0.360 & 0.097 & 12.773\,\std{6.374} & 25.721\,\std{12.829} & 1120.15\,\std{541.11} \\
    \eva{DAGr} & 100K & 0.327 & 0.612 & 0.303 & 0.269 & 0.393 & 0.100 & 17.420\,\std{7.867} & 35.062\,\std{15.827} & 1492.86\,\std{633.42} \\
    \rowcolor{tabalt}\eva{Graph} & 50K & 0.315 & 0.597 & 0.286 & 0.265 & 0.377 & 0.113 & 90.710\,\std{32.329} & 186.041\,\std{65.411} & 9927.57\,\std{2562.73} \\
    \rowcolor{tabalt}\eva{Graph} & 100K & 0.356 & 0.649 & 0.336 & {0.305} & 0.419 & 0.132 & 135.755\,\std{51.407} & 277.780\,\std{104.212} & 14100.42\,\std{4288.47} \\
    \eva{FARSE} & 50K & 0.275 & 0.547 & 0.238 & 0.218 & 0.337 & 0.122 & 0.222\,\std{0.016} & 0.458\,\std{0.032} & 39.43\,\std{1.53} \\
    \eva{FARSE} & 100K & 0.339 & 0.637 & 0.315 & 0.279 & 0.407 & 0.143 & 0.197\,\std{0.007} & 0.407\,\std{0.014} & 37.25\,\std{1.15} \\
    \bottomrule
  \end{tabular}
  \label{tab:length-full}
\end{table*}
\begin{table*}[htb]
  \caption{\textbf{Detailed results on ablation study.} We study the effect of changing the head strides, the number of layers per stage (\#Layers), and the number of input events (\#Events).}
  \centering
  \scriptsize
  \setlength{\tabcolsep}{7.5pt}
  \begin{tabular}{cccccccccccc}
    \toprule
    Head strides & \#Layers & \#Events & mAP$\uparrow$ & AP$_{50}\uparrow$ & AP$_{75}\uparrow$ & AP$_s\uparrow$ & AP$_m\uparrow$ & AP$_l\uparrow$ & MMACs$\downarrow$ & MFLOPS$\downarrow$ & Latency ($\mu$s)$\downarrow$ \\
    \midrule
    \rowcolor{tabgroup}\multicolumn{12}{l}{\emph{Gen1}} \\
    8 & 2 & 50K & 0.339 & 0.634 & 0.312 & 0.262 & 0.416 & 0.169 & 0.047\,\std{0.004} & 0.096\,\std{0.007} & 6.84\,\std{0.35} \\
    \rowcolor{tabalt}8/16 & 2 & 50K & 0.359 & 0.665 & 0.334 & 0.271 & 0.437 & 0.292 & 0.057\,\std{0.005} & 0.116\,\std{0.009} & 7.50\,\std{0.42} \\
    8/16/32 & 2 & 50K & 0.361 & 0.670 & 0.334 & 0.271 & 0.438 & {0.324} & 0.067\,\std{0.006} & 0.136\,\std{0.012} & 8.19\,\std{0.50} \\
    \rowcolor{tabalt}8 & 3 & 50K & 0.367 & 0.668 & 0.350 & 0.284 & 0.447 & 0.227 & 0.076\,\std{0.006} & 0.155\,\std{0.011} & 10.46\,\std{0.52} \\
    8 & 4 & 50K & 0.384 & 0.686 & 0.369 & 0.298 & 0.466 & 0.242 & 0.105\,\std{0.008} & 0.215\,\std{0.016} & 14.23\,\std{0.73} \\
    \rowcolor{tabalt}8 & 2 & 500K & {0.419} & {0.736} & {0.410} & {0.353} & {0.485} & 0.245 & 0.035\,\std{0.001} & 0.072\,\std{0.002} & 5.79\,\std{0.12} \\
    \midrule
    \rowcolor{tabgroup}\multicolumn{12}{l}{\emph{DSEC-Detection}} \\
    8 & 2 & 200K & 0.272 & 0.557 & 0.227 & 0.160 & 0.319 & 0.254 & 0.065\,\std{0.014} & 0.133\,\std{0.029} & 8.31\,\std{1.52} \\
    \rowcolor{tabalt}8/16 & 2 & 200K & 0.318 & 0.600 & 0.289 & 0.166 & 0.355 & 0.393 & 0.085\,\std{0.019} & 0.173\,\std{0.039} & 9.82\,\std{1.81} \\
    8/16/32 & 2 & 200K & {0.346} & {0.634} & {0.319} & 0.173 & {0.372} & {0.490} & 0.104\,\std{0.024} & 0.211\,\std{0.049} & 10.91\,\std{2.12} \\
    \rowcolor{tabalt}8 & 3 & 200K & 0.300 & 0.586 & 0.267 & 0.159 & 0.347 & 0.313 & 0.095\,\std{0.022} & 0.193\,\std{0.044} & 11.17\,\std{2.17} \\
    8 & 4 & 200K & 0.325 & 0.608 & 0.298 & 0.170 & 0.369 & 0.376 & 0.124\,\std{0.029} & 0.253\,\std{0.059} & 14.05\,\std{2.84} \\
    \rowcolor{tabalt}8 & 2 & 2M & 0.310 & 0.594 & 0.285 & {0.210} & 0.357 & 0.238 & 0.031\,\std{0.002} & 0.064\,\std{0.004} & 5.06\,\std{0.28} \\
    \midrule
    \rowcolor{tabgroup}\multicolumn{12}{l}{\emph{PKU-DAVIS-SOD}} \\
    8 & 2 & 50K & 0.162 & 0.375 & 0.115 & 0.109 & 0.257 & 0.197 & 0.058\,\std{0.004} & 0.118\,\std{0.008} & 7.96\,\std{0.46} \\
    \rowcolor{tabalt}8/16 & 2 & 50K & 0.186 & 0.411 & 0.140 & 0.114 & 0.301 & 0.337 & 0.070\,\std{0.005} & 0.144\,\std{0.010} & 8.93\,\std{0.65} \\
    8/16/32 & 2 & 50K & 0.194 & 0.421 & {0.153} & 0.114 & 0.301 & {0.422} & 0.083\,\std{0.006} & 0.169\,\std{0.011} & 9.75\,\std{0.50} \\
    \rowcolor{tabalt}8 & 3 & 50K & 0.181 & 0.402 & 0.138 & 0.120 & 0.295 & 0.254 & 0.093\,\std{0.006} & 0.190\,\std{0.013} & 12.26\,\std{0.67} \\
    8 & 4 & 50K & 0.191 & 0.417 & 0.149 & 0.125 & {0.308} & 0.301 & 0.128\,\std{0.009} & 0.262\,\std{0.017} & 16.61\,\std{0.92} \\
    \rowcolor{tabalt}8 & 2 & 500K & {0.196} & {0.442} & 0.146 & {0.140} & 0.299 & 0.227 & 0.036\,\std{0.000} & 0.074\,\std{0.001} & 6.06\,\std{0.07} \\
    \bottomrule
  \end{tabular}
  \label{tab:ablation}
\end{table*}



\end{document}